\documentclass[10pt,twocolumn,letterpaper]{article}

\usepackage[pagenumbers]{cvpr}

\usepackage{tikz,trimclip}
\usetikzlibrary{arrows.meta}

\definecolor{cvprblue}{rgb}{0.21,0.49,0.74}
\usepackage[breaklinks,colorlinks,allcolors=cvprblue]{hyperref}
\usepackage[normalem]{ulem}
\usepackage{xcolor}
\usepackage{soul}
\setstcolor{brown}

\usepackage{wrapfig}

\def\method{\textsc{Corvolution}}

\title{\method{}: Neural Cortical Surface Evolution}

\author{
Aakash Saboo\textsuperscript{1}\enskip
Diana Aldana Moreno\textsuperscript{2}\enskip
Kaili Liang\textsuperscript{1}\enskip
Davood Shahsavari\textsuperscript{1}\\[0.3em]
Sukanya Singh Kirad\textsuperscript{3}\enskip
Yourong Guo\textsuperscript{1}\enskip
Sanjeev Muralikrishnan\textsuperscript{4}\\[0.3em]
Jonathan O'Muircheartaigh\textsuperscript{1}\enskip
Tiago Novello\textsuperscript{2}\enskip
Emma Robinson\textsuperscript{1}\\[0.8em]
{\small
\textsuperscript{1}King's College London \quad
\textsuperscript{2}IMPA \quad
\textsuperscript{3}LNMIIT \quad
\textsuperscript{4}Dolby}\\[0.5em]
{\small\ttfamily \{aakash.saboo, kaili.liang, davood.shahsavari,}\\
{\small\ttfamily yourong.guo, jonathanom, emma.robinson\}@kcl.ac.uk}\\
{\small\ttfamily \{diana.aldana, tiago.novello\}@impa.br \quad 23uec629@lnmiit.ac.in}\\
{\small\ttfamily sanj.muralikrishnan@dolby.com}
}

\begin{document}

\twocolumn[{%
  \renewcommand\twocolumn[1][]{#1}%
  \maketitle
  \vspace{-1.5em} 
  \begingroup
    \centering
    \includegraphics[width=0.9\textwidth]{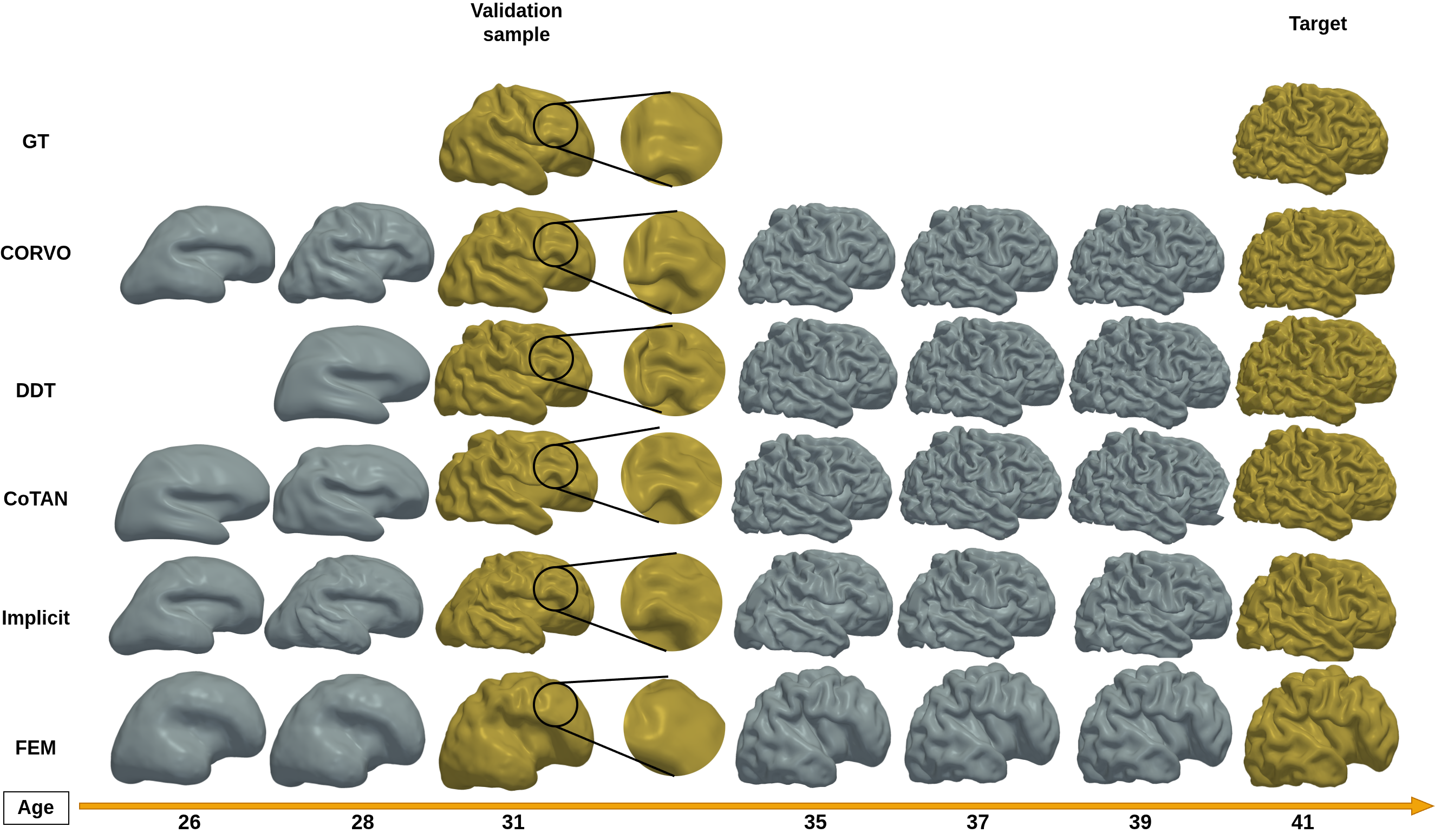}
    \captionof{figure}{\textbf{\method{}} reconstructs spatio-temporally continuous and normal subject-specific cortical growth trajectories from only two anchor points. It recovers the held-out intermediate anatomy (validation sample, 31 weeks; magnified insets) better than the comparison methods.
    % , based on biomechanical growth priors and spectral conditioning to recover the known  emergence of cortical folds. 
    % Our experiments showcase \method{}'s subject-aligned representation against DDT, CoTAN, FEM and Implicit Neural Surface Deformation (Implicit)~\cite{sang_implicit_2025}.
    % 
    }
    \label{fig:teaser}
  \endgroup
  \vspace{0.5em} 
}]

% \begin{figure*}
%   \centering
%   \begin{subfigure}{0.68\linewidth}
%     \fbox{\rule{0pt}{2in} \rule{.9\linewidth}{0pt}}
%     \caption{An example of a subfigure.}
%     \label{fig:short-a}
%   \end{subfigure}
%   \hfill
%   \caption{Example of a short caption, which should be centered.}
%   \label{fig:short}
% \end{figure*}

\begin{abstract}
Modeling subject-specific growth and folding of human cortical surfaces is both clinically vital and computationally challenging. The mechanics of brain folding reflect underlying cellular and molecular processes that lay the foundation for complex cognition; when these processes go wrong, they manifest at the macroscale as shape perturbations, where the severity of malformation strongly predicts later cognitive impairment. Predicting the early signs of cortical malformation from fetal and neonatal brain scans is difficult due to high natural variability in human folding, combined with the cost and logistical challenges of acquiring repeated high-resolution images to map individualized trajectories. To address this, we propose a physics-informed Neural ODE framework for reconstructing normal subject-specific cortical folding trajectories using only two anchor samples. To ensure the model learns mechanically plausible trajectories, we regularize solutions using physics-informed losses and population data-based priors. Results show that our method is able to recover intermediate points in the trajectory while following known cortical folding trends. Code is available at \url{https://github.com/aakash-saboo/Corvolution}.
\end{abstract}

\vspace{-0.2cm}
\section{Introduction}
\label{sec:intro}
Understanding human cortical growth and folding, and how these processes relate to autism, epilepsy, and preterm birth, remains a longstanding challenge \citep{dubois_primary_2008, dimitrova_preterm_2021}. Cortical growth is described~\citep{demirci_consistency_2023, tallinen_growth_2016} as following a fixed temporal sequence, evolving from a smooth, lissencephalic surface before 20 weeks of gestation to a complex, highly folded structure at birth. 
% Primary (low-frequency) folds, such as the central sulcus and sylvian fissure, form first (from week 26 till week 30), are broadly consistent across individuals, and remain conserved throughout development. 
Between weeks 26 to 30 are consolidated the \textit{primary} (low-frequency) folds, structures such as the central sulcus and Sylvian fissure that are broadly consistent across indiviudals and persistent in time.
\textit{Secondary} (mid-frequency) folds gradually emerge between weeks 30 to 36, followed by \textit{tertiary} (high-frequency) folds, from week 36 into the postnatal period, which introduce pronounced individual variability \citep{GERMANAUD20121257, Dienye2026.07.14.736987}.
% This balance between consistency and variability points to an interaction between regional growth dynamics and geometric constraints, though the exact mechanisms remain unclear.

Clinicians most often diagnose diseases by statistically comparing patients against `normative' cohorts of healthy individuals. Such approaches have been successfully applied to organs such as the liver and pancreas \citep{iyer_mesh2ssm_2023, adams_point2ssm_2024, pmlr-v315-watzenbock26a}. However, human cortices exhibit substantial natural morphological variability~\citep{Guo2026-pn,GERMANAUD20121257}, limiting the diagnostic value of statistical outliers and confounding the search for imaging biomarkers of neurodevelopmental conditions. Consequently, it is necessary to instead define `normal' growth relative to the anatomy of each given individual. To achieve this it is important to first characterise the physics underlying cortical folding.

Currently, the best simulations of cortical mechanics model the brain as a hyperelastic tissue with stress-induced folding driven by differential growth of the cortical plate relative to tissue below \citep{tallinen_gyrification_2014, tallinen_growth_2016, alenya_computational_2022, solhtalab_mechanics_2025}. 
This approach requires several mechanical parameters - prescription of growth tensors, material properties, and physical laws - none of which are known for individual subjects. 
Deriving these mechanical parameters requires longitudinal (multi-timepoints) observation of human brain development; yet acquiring MRI scans of developing human fetuses is expensive and highly uncomfortable for the mother, while scanning preterm babies is risky due to their need for intensive care \cite{Xu2022-fs}.
As a result, many early works assumed that cortical growth is uniform in space and time, despite repeated observations from population studies reporting growth rates to be spatially variable \cite{garcia_dynamic_2018,Da_Silva2025-as}. 
While recent work has incorporated population-average growth priors to simulate more realistic folding patterns \cite{hou_biophysical_2026}, no existing approach can capture true subject-specific trajectories.

To address the gap, induced by data scarcity and unknown mechanics, we adress the question of ``What population-level normal growth would look like on an individual?". We frame the inference of subject-specific cortical growth trajectories as a mesh-to-mesh interpolation problem anchored between sparse, temporally-distant MRI snapshots (up to 14 weeks apart). This bridges the lack of longitudinal data by generating dense samples between two time points.  To achieve this, we introduce \method{} (\textsc{Cor}tical e\textsc{volution}), a neural deformation framework driven by instance-optimized, time-conditioned SIRENs \citep{sitzmann_implicit_2020}. To encourage biological plausibility we constrain solutions to follow known normal trajectories \citep{Scott2011-cr, WELLING2020105224, Xu2022-fs, garcia_dynamic_2018, mansour_l_spectral_2025} by inserting population-level priors and physics-informed losses. In summary, our contributions are four-fold:
\begin{enumerate}
\item \textbf{Spatio-temporally continuous trajectories:} dense, continuous subject-specific growth trajectories are recovered from sparsely-acquired snapshots of cortical development - collected many weeks apart.
\item \textbf{Correspondence-free inference:} all mappings are inferred without prior learning of vertex correspondences, enabling robust shape interpolation where surface registration fails (see Sec.~\ref{sec-data_and_preprocessing}).
\item \textbf{Data-Efficient instance optimization} implemented via lightweight MLPs constrained with biophysical priors to enforce normal growth while preserving individual shape,  bypassing the need of large longitudinal data.
\item \textbf{Chronological folding:} Through use of spectral guidance (Sec.~\ref{sec-population-priors}) we control the emergence of primary, secondary, and tertiary cortical folds.

\end{enumerate}

\begin{figure*}[!t]
    \centering
    \input{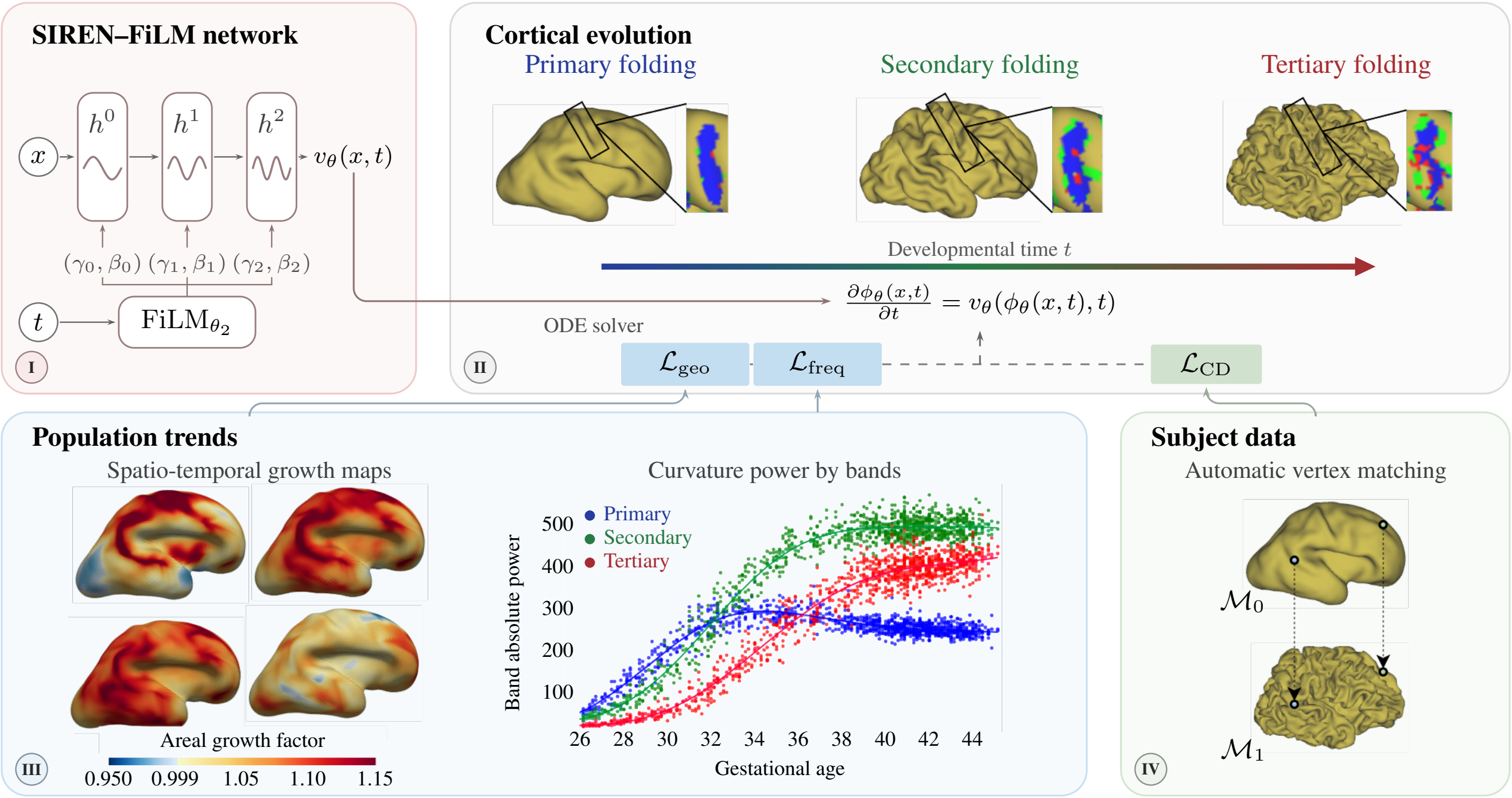}
\caption{\textbf{Overview of \method{}.}
(I) A neural ODE integrates a vector field $v_\theta$ parameterized by a time-conditioned
SIREN--FiLM network to generate the evolving cortical surface. (II) 
The geometric loss $\mathcal{L}_{\mathrm{geo}}$ and spectral loss
$\mathcal{L}_{\mathrm{freq}}$ guide the trajectory according to population
trends, while $\mathcal{L}_{\mathrm{CD}}$ (IV) aligns the final deformed surface with
subject-specific anatomy.
The cortical insets show dominant frequency band segmentations and developmental progression of B4, B5, and B6 band. As the developmental time progresses, area dominated by \textcolor[HTML]{287B45}{secondary}(B5) and \textcolor[HTML]{A72C32}{tertiary}(B6) folds increases.
(III) spectral plot shows band powers associated with
\textcolor[HTML]{273C9C}{primary}(B4),
\textcolor[HTML]{287B45}{secondary}(B5), and
\textcolor[HTML]{A72C32}{tertiary}(B6) folding across time.
Growth-maps(4/18 shown for brevity) indicate the areal growth factor.}
\label{fig:method-overview}
\end{figure*}

\section{Related Work}
 Traditionally, the computer-graphics community has tackled mesh-to-mesh interpolation by first computing explicit vertex-to-vertex correspondences using general shape-matching methods - such as deep functional maps \citep{Ovsjanikov2012-zf, zhuravlev_denoising_2025, Litany2017-eg, bastian_hybrid_2024, Cao2023-bj} and deep feature-based correspondence approaches \citep{Sharp2022-ke, Xie2015-bt} - and then leveraging those matches to produce plausible interpolations. Many widely used methods deform vertices according to local deformation cues, including as-rigid-as-possible (ARAP) interpolation \citep{noauthor_as-rigid-as-possible_nodate} and PriMo \citep{botsch_primo_nodate}. Other approaches rely on time-dependent deformation fields, such as NeuroMorph \citep{eisenberger_neuromorph_2021}, SmS \citep{cao_spectral_2024}, and Canfields \citep{wang_canfields_2025}, often supplemented by physical constraints like volume conservation \citep{sang_4deform_2025, sang_implicit_2025}, angle preservation \citep{hartshorne_arc-flow_2025}, or areal preservation \citep{noauthor_as-rigid-as-possible_nodate}.
Despite these advances, these methods are ill-suited for capturing cortical surface deformation. They fundamentally clash with the biophysical realities of cortical development, which features substantial tangential growth and mechanical buckling that drive massive volumetric and areal changes. Furthermore, their problem formulations lack the evolving time-varying dynamics required to model chronological (primary$\rightarrow$secondary$\rightarrow$tertiary) brain folding.

To address these challenges in medical imaging, specialised cortical mapping techniques - such as Multimodal Surface Matching (MSM) \citep{Robinson2014-ck, robinson_multimodal_2018, 10.1007/978-3-031-73480-9_25} and Spherical Demons \citep{yeo_spherical_2010} - simplify the correspondence problem by projecting anatomies onto spheres. Rather than tackling complex direct mappings between highly variable 3D shapes, these methods optimize a 2D spherical mapping driven by shape feature sets like mean curvature and sulcal depth. Building upon this surface-matching foundation, neuroimaging methods such as CoTAN \citep{10.1007/978-3-031-43901-8_30} warp a template mesh to reconstruct an individual’s cortical mesh from MRI data through learned time-varying velocity fields. A subsequent extension, DDT \citep{wu_drawing_2025}, sought to generate biologically plausible intermediate meshes during template-to-target deformation. Although DDT attempts to learn developmental dynamics directly from data, it struggles to capture folding dynamics reliably, as demonstrated in Sec.~\ref{sec:results}.

In contrast, we adapt instance-optimized Sinusoidal Representation (SIREN) MLPs - originally designed for image reconstruction\citep{sitzmann_implicit_2020} - to model dynamic cortical folding. Recent works \citep{novello2025tuning,liu_finer_2023, alsakabi_fm-siren_2025,3540261.3540936,saragadam2022miner, lindell2021bacon,10658398} encode static spatial frequencies of an image by limiting the frequencies of sin activation and weights of the MLP. In Sec.~\ref{sec-deformation-model} we extend this framework across time to sequentially capture primary (low-frequency), secondary (mid-frequency), and tertiary (high-frequency) folds on cortical meshes.

\section{Method}
We introduce \method{} to model cortical development between a source and target surface as a neural ODE parameterized by a FiLM(Feature-Wise Linear Modulation)-conditioned~\citep{perez2018film} SIREN MLP~\citep{sitzmann_implicit_2020}. Our framework combines subject-specific target matching with geometric and spectral losses that enforce population priors on time-varying areal growth and folding, respectively. This formulation reconstructs individual anatomy along normal developmental trajectories. Fig.~\ref{fig:method-overview} provides an overview of \method{}.

\subsection{Problem setting}\label{training}\label{sec-training}
Given a source cortical mesh $\mathcal{M}_0$ at $26$ gestational weeks and an individual target mesh $\mathcal{M}_1$ at $a \in [27, 44]$, we seek a continuous deformation of $\mathcal{M}_0$ that captures individual anatomy without requiring \textit{{vertex correspondences}}.

We model the deformation vector field using a neural network $v_\theta$. For each vertex $x$ of $\mathcal{M}_0$, its trajectory over normalized time $t \in [0,1]$ follows the neural ODE~\citep{chen2018neural}:
\begin{equation}\label{eq:velocity-ode}
\begin{aligned}
    \frac{\partial \phi_\theta(x,t)}{\partial t} = v_\theta\big(\phi_\theta(x,t),t\big), \quad  \phi_\theta(x,0) = x.
\end{aligned}
\end{equation}
Integrating this initial-value problem gives the deformation $\phi_\theta(x,t) = x + \int_0^t
v_\theta\big(\phi_\theta(x,\tau),\tau\big)\,d\tau$,
which maps the source mesh $\mathcal{M}_0$ to
$\mathcal{M}_0^t = \phi_\theta(\mathcal{M}_0,t)$ at any
$t \in [0,1]$. To evaluate the developmental trajectory at weekly
intervals, we partition $[0,1]$ into $K = a - 26$ equal
subintervals of length $\Delta t = 1/K$.
Evaluating $\phi_\theta$ at $t_k = k/K$, for $k = 0,\dots,K$,
yields the weekly meshes $\mathcal{M}_0^{t_k}$,
corresponding to gestational ages $a_k \!=\! 26 \!+\! k$ weeks.
Since $t_K \!=\! 1$, we denote the final deformed mesh by
$\widehat{\mathcal{M}}_1 \!:=\! \mathcal{M}_0^{t_K}
\!=\! \phi_\theta(\mathcal{M}_0,1)$.

We optimize $\theta$ to fit $\widehat{\mathcal{M}}_1$
to the subject-specific target mesh $\mathcal{M}_1$.
Because dense subject-specific intermediate meshes are unavailable,
we guide the trajectory using priors derived from population data.
A geometric loss $\mathcal{L}_{\mathrm{geo}}$
prescribes spatial growth, limits elastic distortion relative
to this growth, promotes spatial smoothness, and penalizes
squared velocity. A spectral loss
$\mathcal{L}_{\mathrm{freq}}$ encourages the
curvature power spectra of intermediate surfaces to match
age-matched population averages.
Thus, we learn the vector field parameters $\theta$ by
minimizing the combined loss:
\begin{multline}\label{eq:training-objective}
  \! \!\!\! \mathcal{L}(\theta)
    \!=\! \lambda_{\mathrm{CD}}\mathcal{L}_{\mathrm{CD}}
    \bigl(\widehat{\mathcal{M}}_1,\mathcal{M}_1\!\bigr)
    + \mathcal{L}_{\mathrm{geo}}(\theta)
    + \!\lambda_{\mathrm{freq}}\mathcal{L}_{\mathrm{freq}}(\theta),\!
\end{multline}
where $\mathcal{L}_{\mathrm{CD}}$ is the Chamfer loss that
compares the final deformed mesh $\widehat{\mathcal{M}}_1$
with the target mesh $\mathcal{M}_1$.

% Next, we explain the geometric and frequency terms, then introduce the vector-field parameterization and time conditioning.

\subsection{Geometric regularization}\label{sec-geometric-loss}
We want cortical evolution to be spatially smooth and accommodate prescribed areal growth with limited elastic distortion. While we don't know completely what growth should be for any given individual, we can approximately infer it from a population of individuals whose ages (at scan) span the gestational window of interest. We can do this by aligning all surfaces to a population-average template $\overline{\mathcal{M}}$; then resampling the template mesh topology onto each individual giving us face correspondence across all samples. The area $\bar{A}_j(a_k)$ of each face $f_j$ across gestation is then fit using Generalized additive models for location, scale, and shape (GAMLSS) \citep{garcia_dynamic_2018, Da_Silva2025-as,Ge2024-yg} from which growth between subsequent weeks may be estimated from:
\begin{equation}
    g_j(a_k) = \frac{\bar{A}_j(a_{k+1})}{\bar{A}_j(a_k)},
\end{equation}
Thus we prescribe growth as an isotropic normative tangential growth tensor on face $f_j$ as $\mathbf{F}_g^{(j)}(a_k) = \sqrt{g_j(a_k)}\,\mathbf{I}_2$, where $\mathbf{I}_2$ is the $2\times 2$ identity matrix. More details on pre-processing and surface registration are provided in Sec \ref{sec-data_and_preprocessing}. Details of curve fitting are provided in the Supplementary material.

\paragraph{Biomechanical constraints:}\label{Biomechanical Constraints}
Following standard continuum biomechanics, we model the cortical surface as an isotropic, hyperelastic material governed by the Neo-Hookean constitutive law. Between each pair of consecutive weekly meshes $\mathcal{M}_0^{t_k}$ and $\mathcal{M}_0^{t_{k+1}}$ for $k \in \{0, \dots, K-1\}$ (at gestational ages $a_k$ and $a_{k+1}$, respectively), let $\mathbf{F}^{j}(a_k) \in \mathbb{R}^{2\times 2}$ denote the tangential deformation gradient on triangular face $f_j$, expressed in oriented orthonormal tangent frames. Following the multiplicative decomposition of growth mechanics \citep{tallinen_growth_2016}, we split $\mathbf{F}^{j}(a_k)$ into prescribed, stress-free biological growth $\mathbf{F}_g^{j}(a_k)$ and stress-inducing elastic deformation $\mathbf{F}_e^{j}(a_k)$:
\begin{equation}
    \mathbf{F}^{j}(a_k) = \mathbf{F}_g^{j}(a_k)\,\mathbf{F}_e^{j}(a_k).
\end{equation}
Factoring out prescribed growth isolates the step-wise elastic deformation tensor $\mathbf{F}_e^{j}(a_k) = \mathbf{F}^{j}(a_k)\bigl(\mathbf{F}_g^{j}(a_k)\bigr)^{-1}$ on each face $f_j$, which we penalize using an isotropic Neo-Hookean strain-energy density decomposed into shear and areal components:
\begin{equation}\label{eq:strain-energy-density}
\begin{aligned}
    W\bigl(\mathbf{F}_e^{j}(a_k)\bigr) &= \frac{\mu}{2}\left(\frac{\operatorname{tr}\bigl(\mathbf{F}_e^{j}(a_k)^T\mathbf{F}_e^{j}(a_k)\bigr)}{\det\bigl(\mathbf{F}_e^{j}(a_k)\bigr)}-2\right) \\
    &\quad + \frac{\kappa}{2}\Bigl(\det\bigl(\mathbf{F}_e^{j}(a_k)\bigr)-1\Bigr)^2,
\end{aligned}
\end{equation}
defined for $\det\bigl(\mathbf{F}_e^{j}(a_k)\bigr) > 0$. Here, $\det\bigl(\mathbf{F}_e^{j}(a_k)\bigr)$ is the local elastic areal ratio, and $\mu,\kappa > 0$ are the surface shear and areal bulk moduli (with $\kappa \gg \mu$ favoring nearly area-preserving elastic deformation).
Integrating the piecewise-constant elastic strain energy over each weekly mesh $\mathcal{M}_0^{t_k}$ and summing across all $K$ consecutive transitions yields the total hyperelastic penalty $\mathcal{L}_{\mathrm{hyper}}$. We combine $\mathcal{L}_{\mathrm{hyper}}$ with a continuous-time Laplacian penalty $\mathcal{L}_{\mathrm{lap}}$ for spatial smoothness and a kinetic penalty $\mathcal{L}_{\mathrm{kin}}$ on squared velocity to form our geometric loss:
\begin{equation*}\label{eq:geometric-loss}
    \mathcal{L}_{\mathrm{geo}}(\theta) = \lambda_{\mathrm{lap}}\mathcal{L}_{\mathrm{lap}}(\theta) + \lambda_{\mathrm{kin}}\mathcal{L}_{\mathrm{kin}}(\theta) + \lambda_{\mathrm{hyper}}\mathcal{L}_{\mathrm{hyper}}(\theta),
\end{equation*}
where
\begin{align*}
    \mathcal{L}_{\mathrm{lap}}(v_\theta) &= \sum_{k=0}^{K-1} \sum_{v_i \in \mathcal{M}_0^{t_k}} \bigl\|(\Delta v_\theta)_i(t_k)\bigr\|_2^2 \, A_i(t_k), \\
    \mathcal{L}_{\mathrm{kin}}(v_\theta) &= \sum_{k=0}^{K-1} \sum_{v_i \in \mathcal{M}_0^{t_k}} \bigl\|v_\theta(x_i, t_k)\bigr\|_2^2 \, A_i(t_k), \\
    \mathcal{L}_{\mathrm{hyper}}(\phi_\theta) &= \sum_{k=0}^{K-1} \sum_{f_j \in \mathcal{M}_0^{t_k}} W\bigl(\mathbf{F}_e^{j}(a_k)\bigr)\,A_j(t_k).
\end{align*}
Here, $\Delta$ denotes the discrete cotangent Laplace-Beltrami operator, $(\Delta v_\theta)_i(t_k)$ is the discrete Laplacian of the velocity field at vertex $v_i \in \mathcal{M}_0^{t_k}$ with spatial position $x_i$ and lumped vertex area $A_i(t_k)$, and $A_j(t_k)$ denotes the area of triangular face $f_j \in \mathcal{M}_0^{t_k}$. $\lambda_{lap}$, $\lambda_{kin}$, $\lambda_{hyper}$ denotes the weights of Laplacian, kinetic and hyperelastic losses.

\begin{figure*}[!t]
\centering
\begingroup

\definecolor{spectralBlue}{HTML}{1F77B4}
\definecolor{spectralOrange}{HTML}{FF7F0E}
\definecolor{spectralGreen}{HTML}{2CA02C}
\definecolor{spectralRed}{HTML}{D62728}
\definecolor{spectralPurple}{HTML}{9467bd}

% Arguments:
% x-left, x-right, y-zero, y-scale, y-max, y-step, band
\newcommand{\spectralpanel}[7]{%
    \resizebox{0.325\linewidth}{!}{%
        \begin{tikzpicture}[
            x=\linewidth,
            y=0.20152\linewidth,
            every node/.style={inner sep=0pt},
            tick/.style={font=\fontsize{6}{7}\selectfont},
            axis/.style={font=\fontsize{7}{8}\selectfont}
        ]
            % Retain the plot without its original axis labels.
            \begin{scope}
                \clip (#1,0.119) rectangle (#2,0.985);
                \node[anchor=south west,inner sep=0pt] at (0,0)
                    {\includegraphics[width=\linewidth]
                        {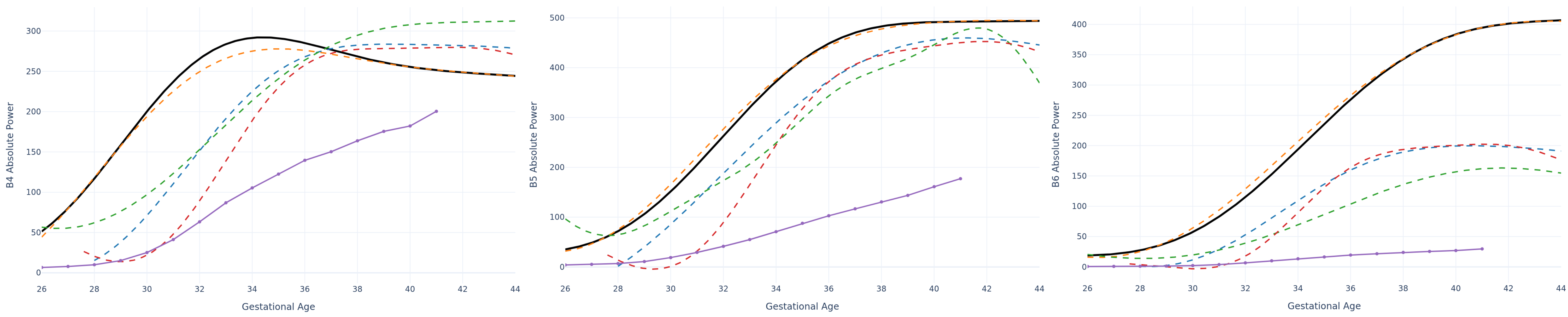}};
            \end{scope}

            % Remove the original legend from the middle panel.
            \ifnum#7=5
                \fill[white]
                    (0.557,0.225) rectangle (0.664,0.490);
            \fi

            % Horizontal tick labels.
            \foreach \age in {26,30,34,38,42,44} {
                \pgfmathsetmacro{\xx}{
                    #1+(#2-#1)*(\age-26)/18
                }
                \node[tick,anchor=north] at (\xx,0.085)
                    {$\age$};
            }

            % Vertical tick labels.
            \foreach \value in {0,#6,...,#5} {
                \node[tick,anchor=east]
                    at ({#1-0.012},{#3+#4*\value})
                    {$\value$};
            }

            % Vertical title, separated from the tick labels.
            \node[axis,rotate=90]
                at ({#1-0.052},0.55)
                {$B_{#7}$ absolute power};

            % Horizontal title inside the plot, above ticks 42--44.
            \node[axis,anchor=south east]
                at ({#2-0.005},0.145)
                {Gestational age};

            % Tight bounds reduce gaps between plots and legend.
            \pgfresetboundingbox
            \path[use as bounding box]
                ({#1-0.064},-0.005)
                rectangle ({#2+0.005},1.005);
        \end{tikzpicture}%
    }%
}

\spectralpanel{0.029}{0.333}{0.121}{0.00265}{300}{50}{4}
\hfill
\spectralpanel{0.365}{0.665}{0.160}{0.001575}{500}{100}{5}
\hfill
\spectralpanel{0.697}{0.996}{0.160}{0.00191}{400}{100}{6}

\par\vspace{0pt}

% Shared legend with matching line and text colors.
\newcommand{\spectralkey}[2]{%
    \tikz[baseline=-0.5ex]
        \draw[#1,line width=0.6pt,#2]
            (0,0)--(0.25,0);%
}

{\scriptsize
\setlength{\tabcolsep}{4pt}
\begin{tabular}{@{}ccccc@{}}
    \spectralkey{black}{} Population curve &
    \textcolor{spectralBlue}{%
        \spectralkey{spectralBlue}{dashed} DDT mean} &
    \textcolor{spectralOrange}{%
        \spectralkey{spectralOrange}{dashed} \method{} mean} &
    \textcolor{spectralGreen}{%
        \spectralkey{spectralGreen}{dashed} Implicit mean} &
    \textcolor{spectralRed}{%
        \spectralkey{spectralRed}{dashed} CoTAN mean}
    \textcolor{spectralPurple}{%
        \spectralkey{spectralPurple}{dashed} FEM}
\end{tabular}
}

\endgroup
\caption{\method{} closely follows the temporal trajectory
of the spectral bands, which reflect the amount of primary, secondary and tertiary folds formed. Zoom required}
\label{fig:spectral_bands}
\end{figure*}

\subsection{Population spectral priors}\label{sec-population-priors}
Prior works~\citep{Dienye2026.07.14.736987,GERMANAUD20121257} showed that decomposing cortical curvature onto the eigenmodes of the surface Laplacian yields a spatial frequency hierarchy that reflects the chronological sequence of cortical folding (primary $\rightarrow$ secondary $\rightarrow$ tertiary). Motivated by this, we construct an age-dependent population prior over the curvature power spectrum.

Specifically, we decompose the population-averaged cortical white matter template $\overline{\mathcal{M}}$, into $P$ orthonormal eigenfunctions $\{\psi_p\}_{p=0}^{P-1}$ of its Laplace-Beltrami operator:
\begin{equation*}
    -\Delta_{\overline{\mathcal{M}}} \psi_p = \lambda_p \psi_p, \qquad 0 = \lambda_0 \leq \lambda_1 \leq \dots \leq \lambda_{P-1}.
\end{equation*}
Using the pre-computed template-to-subject mappings (Sec. \ref{sec-data_and_preprocessing}), we project the mean curvature $H$ of each cortical surface in the dataset onto the eigenbasis of $\overline{\mathcal{M}}$ to obtain its spectral coefficients 
$
    c_p = \big\langle H,\, \psi_p \big\rangle.
$
To separate macroscopic shape from hierarchical folding scales, we partition the power spectrum $\{|c_p|^2\}_{p=0}^{P-1}$ into $B = 7$ dyadic frequency bands, denoted by index sets $\mathcal{B}_b \subset \{0, \dots, P-1\}$ for $b \in \{0, \dots, B-1\}$, defined via a frequency-doubling criterion~\citep{GERMANAUD20121257}. Here, $\mathcal{B}_0$ corresponds to the constant eigenmode, $\mathcal{B}_1, \mathcal{B}_2, \mathcal{B}_3$ capture the global macroscopic shape of the brain, and $\mathcal{B}_4, \mathcal{B}_5, \mathcal{B}_6$ capture primary, secondary, and tertiary folding energy, respectively~\citep{GERMANAUD20121257,Dienye2026.07.14.736987}. For any given surface, the average spectral power within band $b$ is computed as
\begin{equation}
    P_b = \frac{1}{|\mathcal{B}_b|} \sum_{p \in \mathcal{B}_b} |c_p|^2.
\end{equation}

Analogous to the normative areal growth trajectories in Sec.~\ref{sec-geometric-loss}, we estimate population-average spectral energy trajectories across gestation by fitting GAMLSS regression curves~\citep{garcia_dynamic_2018, Da_Silva2025-as,Ge2024-yg} to the band-averaged powers $P_b$ across gestational age $a_k$ for $k \in \{0, \dots, K-1\}$ using all samples in the dataset. This yields smooth, age-dependent normative band energy curves $\bar{P}_b(a_k)$ for each frequency band.

During forward evolution, at gestational age $a_k$, we compute the mean curvature $H(a_k)$ of the deforming mesh $\mathcal{M}_0^{t_k}$, project it onto $\{\psi_p\}_{p=0}^{P-1}$, and evaluate its band-averaged spectral energy $P_b(a_k)$. We then supervise the folding hierarchy via a weighted mean squared error (MSE) loss between the deforming mesh's band energy and the normative population band energy across the primary ($\mathcal{B}_4$), secondary ($\mathcal{B}_5$), and tertiary ($\mathcal{B}_6$) folding bands:
\begin{equation}\label{eq:frequency-loss}
    \mathcal{L}_{\mathrm{freq}}(\phi_{\theta}) = \sum_{b=4}^{6} \lambda_b \left( P_b(a_k) - \bar{P}_b(a_k) \right)^2,
\end{equation}
where $\lambda_b$ weights the contribution of frequency band $b$. More details on curve fitting and band formation is provided in the supplementary.

\subsection{SIREN-FiLM: time-conditioned velocity fields}\label{sec-deformation-model}

\begin{wrapfigure}{r}{0.62\linewidth}
\centering
\begingroup

\newsavebox{\FfiveSource}
\sbox{\FfiveSource}{%
  \includegraphics[width=1800pt,height=1979pt]{%
    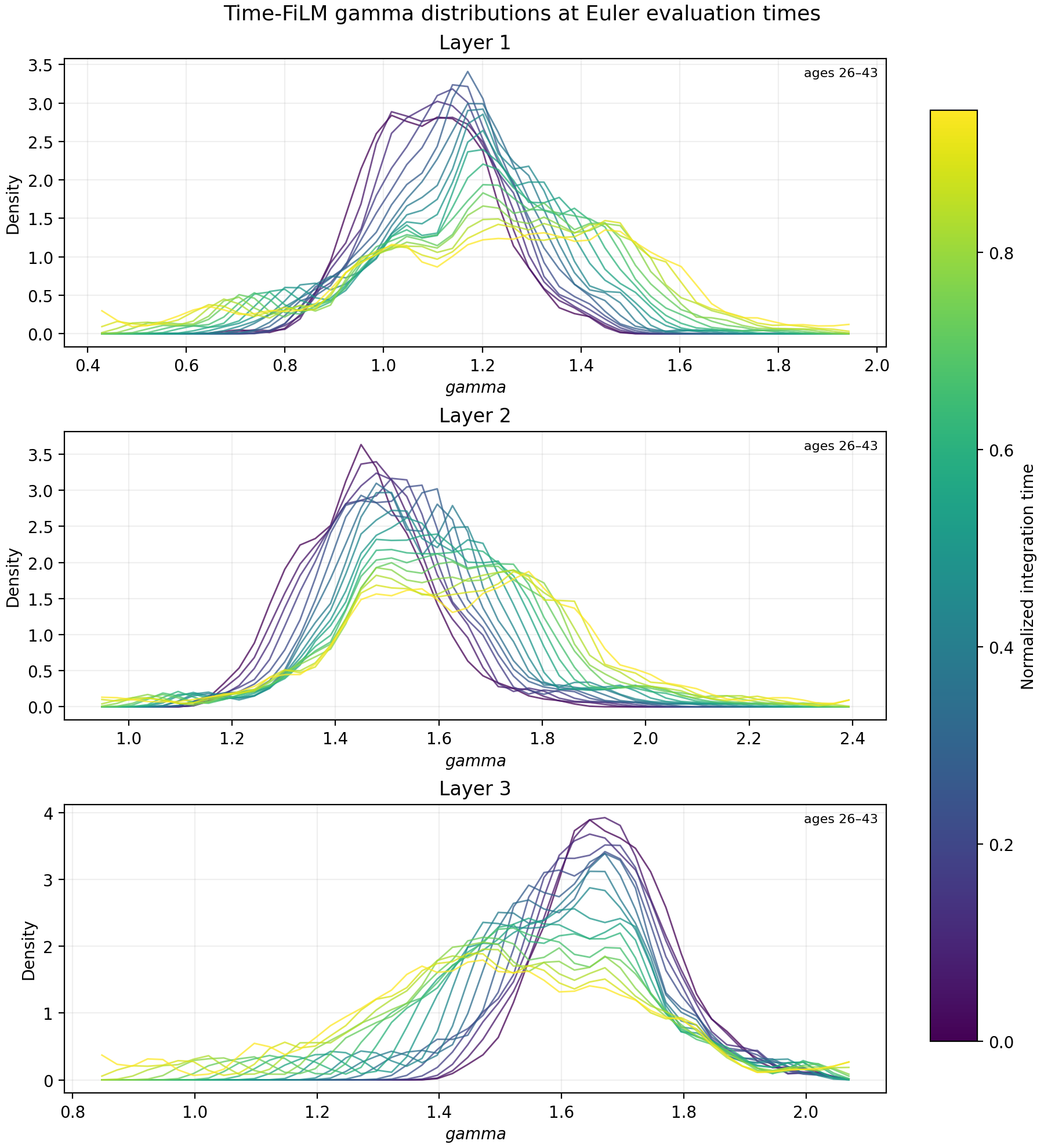}}

% Crop helper:
% optional clipping instructions, left, top, right, bottom,
% display width, and display height.
\newcommand{\FfiveCrop}[7][]{%
  \resizebox{#6}{#7}{%
    \begin{tikzpicture}[x=1pt,y=-1pt]
      \begin{scope}
        \clip (#2,#3) rectangle (#4,#5);
        #1
        \node[anchor=north west,inner sep=0pt,outer sep=0pt]
          at (0,0) {\usebox{\FfiveSource}};
      \end{scope}
      \pgfresetboundingbox
      \path[use as bounding box]
        (#2,#3) rectangle (#4,#5);
    \end{tikzpicture}%
  }%
}

% Dimensions and compact spacing.
% Reserve 14pt on the left (Density + y-ticks) and 20pt on the right (colorbar + Time t).
\pgfmathsetlengthmacro{\FfivePlotW}{\linewidth-34pt}
\pgfmathsetlengthmacro{\FfivePlotH}{0.352*\FfivePlotW}
\pgfmathsetmacro{\FfiveW}{\FfivePlotW/1pt}
\pgfmathsetmacro{\FfiveH}{\FfivePlotH/1pt}
\pgfmathsetmacro{\FfiveFullW}{\linewidth/1pt}

\pgfmathsetmacro{\FfiveLeft}{14}
\pgfmathsetmacro{\FfiveTop}{7}
\pgfmathsetmacro{\FfiveGap}{11}
\pgfmathsetmacro{\FfiveStep}{\FfiveH+\FfiveGap}
\pgfmathsetmacro{\FfiveBottom}{%
  \FfiveTop+2*\FfiveStep+\FfiveH}

\begin{tikzpicture}[
  x=1pt,y=-1pt,
  font=\normalfont\fontsize{6}{7}\selectfont,
  every node/.style={inner sep=0pt,outer sep=0pt},
  tick/.style={draw=black!65,line width=.25pt}
]
  \node at ({\FfiveLeft+\FfiveW/2},0) {Ages 26--43 weeks};

  % Original plot interiors, with raster text removed.
  \foreach \row/\layer/\srcTop/\srcBottom/\ageTop/\ageBottom in {
    0/1/99/599/112/140,
    1/2/742/1241/756/783,
    2/3/1384/1884/1398/1427
  }{
    \pgfmathsetmacro{\panelTop}{%
      \FfiveTop+\row*\FfiveStep}

    \node[anchor=north west] at (\FfiveLeft,\panelTop) {%
      \FfiveCrop[
        \pgfseteorule\clip
          (109,\srcTop) rectangle (1529,\srcBottom)
          (1383,\ageTop) rectangle (1517,\ageBottom);
      ]{109}{\srcTop}{1529}{\srcBottom}
       {\FfivePlotW}{\FfivePlotH}};

    \draw[draw=black!55,line width=.25pt]
      (\FfiveLeft,\panelTop) rectangle
      ({\FfiveLeft+\FfiveW},{\panelTop+\FfiveH});

    % All layer labels inherit the same font and size.
    \ifnum\layer=3
      \node[anchor=north west]
        at ({\FfiveLeft+4},{\panelTop+4}) {Layer \layer};
    \else
      \node[anchor=north east]
        at ({\FfiveLeft+\FfiveW-4},{\panelTop+4}) {Layer \layer};
    \fi
  }

  % X-axis ticks at the original data positions.
  \foreach \row/\px/\ticktext in {
    0/150.2/0.4,0/490.4/0.8,0/830.7/1.2,
    0/1171.0/1.6,0/1511.2/2.0,
    1/220.5/1.0,1/576.9/1.4,
    1/934.3/1.8,1/1290.7/2.2,
    2/123.6/0.8,2/545.6/1.2,
    2/967.6/1.6,2/1389.6/2.0
  }{
    \pgfmathsetmacro{\tickX}{%
      \FfiveLeft+(\px-109)/1420*\FfiveW}
    \pgfmathsetmacro{\axisY}{%
      \FfiveTop+\row*\FfiveStep+\FfiveH}

    \draw[tick]
      (\tickX,\axisY) -- (\tickX,{\axisY-1.5});

    \node at (\tickX,{\axisY+5}) {\ticktext};
  }

  % Y-axis ticks, preserving each panel's original scale.
  \foreach \row/\srcTop/\srcHeight/\py/\ticktext in {
    0/99/500/574.1/0,0/99/500/442.0/1,
    0/99/500/308.9/2,0/99/500/176.8/3,
    1/742/499/1216.6/0,1/742/499/1093.0/1,
    1/742/499/969.5/2,1/742/499/844.0/3,
    2/1384/500/1861.0/0,2/1384/500/1630.0/2,
    2/1384/500/1400.0/4
  }{
    \pgfmathsetmacro{\tickY}{%
      \FfiveTop+\row*\FfiveStep
      +(\py-\srcTop)/\srcHeight*\FfiveH}

    \draw[tick] (\FfiveLeft,\tickY) -- ({\FfiveLeft+1.5},\tickY);

    \node[anchor=east] at ({\FfiveLeft-3},\tickY) {\ticktext};
  }

  % Shared axis labels.
  \node[rotate=90]
    at (3,{(\FfiveTop+\FfiveBottom)/2}) {Density};

  \node at ({\FfiveLeft+\FfiveW/2},{\FfiveBottom+11})
    {FiLM scale $\gamma$};

  % Original time colorbar with LaTeX labels.
  \pgfmathsetmacro{\barX}{\FfiveFullW-16}
  \pgfmathsetmacro{\barH}{\FfiveBottom-\FfiveTop}

  \node at ({\barX+1.5},0) {Time $t$};

  \node[anchor=north west] at (\barX,\FfiveTop) {%
    \FfiveCrop{1602}{187}{1686}{1798}{3pt}{\barH pt}};

  \foreach \py/\ticktext in {
    1794.4/0.0,
    1454.2/0.2,
    1113.9/0.4,
    773.7/0.6,
    433.4/0.8
  }{
    \pgfmathsetmacro{\tickY}{%
      \FfiveTop+(\py-187)/1611*\barH}

    \draw[tick]
      ({\barX+3},\tickY) -- ({\barX+4},\tickY);

    \node[anchor=west]
      at ({\barX+5},\tickY) {\ticktext};
  }

  % Tight bounding box strictly within [0, \linewidth].
  \pgfresetboundingbox
  \path[use as bounding box]
    (0,-5) rectangle (\FfiveFullW,{\FfiveBottom+14});
\end{tikzpicture}
\endgroup

% Reduce the space between the figure and its caption.
\setlength{\abovecaptionskip}{2pt}
\caption{FiLM scale distributions at Euler integration steps,
colored by normalized time $t$. Zoom required.}
\label{fig:film-ablation}
\end{wrapfigure}
We aim to infer a series of intermediate cortical anatomies that plausibly encode weekly growth. Thus, we must embed some understanding of the concept of time into the model.  Directly feeding $(x,t)$ into a SIREN doesn't encode the chronological formation of folds (More details in the Supplementary material). Therefore, we propose to parametrize the vector field $v_\theta$ using a SIREN network $\mathcal{F}_{\theta_1}$ conditioned with time-dependent feature-wise linear modulation (FiLM), so that time directly modulates the frequencies throughout the network. A ReLU network, denoted $\operatorname{FiLM}_{\theta_2}$, with $\theta=(\theta_1,\theta_2)$, maps time $t$ onto modulation parameters:
\begin{equation}\label{eq-velocity-parametrization}
    v_\theta(x,t)\!=\!\mathcal{F}_{\theta_1}\bigl(x;\gamma(t),\beta(t)\bigr),
    \; (\gamma(t),\beta(t))=\operatorname{FiLM}_{\theta_2}(t),
\end{equation}
These apply component-wise scale $\gamma_i(t)$ and shifts $\beta_i(t)$ to each layer $i=0,\dots,d$, with $d\geq1$:
\begin{equation}\label{eq-film-layer}
    \tilde h^i(x,t)=\gamma_i(t)\odot h^i(x,t)+\beta_i(t).
\end{equation}
Here,  $h^i$ is the sine activation before modulation: $h^0(x,t)=\sin(W^0x+b^0)$ and $h^i(x,t)=\sin\bigl(W^i\tilde h^{i-1}(x,t)+b^i\bigr)$ for $i\geq1$. Weights $W^i$ absorb the SIREN frequency scale, and $b^i$ are the biases. A final affine layer gives the time-dependent vector field $v_\theta(x,t)=C\tilde h^d(x,t)+e$. 
This parametrization allows the vector field's spectral amplitudes to vary along the deformation with the population priors and losses, thus guiding the learned deformation towards encoding biological age.

% \begin{figure*}
%     \centering
%     \includegraphics[width=0.9\linewidth]{images/growth_map_comparison.drawio (2).png}
%     \caption{\method{} closely follows population level spatio-temporal growth maps which govern the areal expansion of different regions of the cortex. The region of expansion shifts over time as demonstrated by the white arrows. DDT follows incorrect pattern.}
%     \label{fig:Growth_map}
% \end{figure*}

% Preamble:
% \usepackage{tikz}

\subsection{Spectral Conditioning}\label{spectral evolution}

While FiLM controls the overall spatial scaling of the vector field, we leverage the theoretical framework of TUNER (Tuning Sinusoidal Networks) \citep{novello2025tuning} to govern which frequency components dominate at any moment in time. 
Specifically, TUNER's amplitude-phase expansion allow us to express the vector field $v_\theta$ as a sum of sinusoidal harmonics with frequencies given by integer combinations of the input weights $W^0$ $\left(\langle l, W^0 \rangle = \sum_{i=1}^{m}l_i W^0_i \text{ for } l\in\mathbb{Z}^m\right)$ and amplitudes $\alpha$ determined by the hidden weights. 

\begin{table*}[!t]
  \centering
  \caption{\textbf{Quantitative comparison.}
Best results are shown in \textbf{bold}, and second-best results
are \underline{underlined}.Values represent mean and std across 3 runs.} 
  \label{tab:surface_evolution_results}
  \resizebox{\textwidth}{!}{%
  \begin{tabular}{@{}lcccccccc@{}}
    \toprule
    Method & SIF (\%) $\downarrow$ & Band MAE $\downarrow$ & $\text{CD}_{I}\,(10^{-2})\downarrow$& $\text{CD}_{T}\,(10^{-2})\downarrow$& $\text{SWD}_{I}\,(10^{-4})\downarrow$& $\text{SWD}_{T}\,(10^{-4})\downarrow$& Age (MAE) $\downarrow$ & $\text{NCC}_{\text{input}}\uparrow$  \\
    \midrule
    DDT               & $\mathbf{0.01 \pm 0.003}$ & \underline{$152.68 \pm 30.45$}& \underline{$2.53 \pm 0.6$}& $\mathbf{0.55 \pm 0.14}$& \underline{$4.14 \pm 0.3$}& $\mathbf{0.39 \pm 0.02}$& \underline{$1.23 \pm 0.92$}         & $0.16 \pm 0.31$          \\
    CoTAN             & $0.52 \pm 0.04$           & $193.71 \pm 26.44$& $4.96 \pm 0.5$& $0.642 \pm 0.22$& $24.13 \pm 3.12$& $0.47 \pm 0.04$& $2.32 \pm 0.86$         & $0.21 \pm 0.42$          \\
    Implicit-explicit & $0.20 \pm 0.03$           & $174.29 \pm 15.88$& $3.44 \pm 0.3$& $0.671 \pm 0.24$& $8.72 \pm 0.54$& $2.12\pm 0.66$& $2.45 \pm 0.77$         & $0.19 \pm 0.33$          \\
    FEM& 0& 264.16& 5.1& 5.6& 29.54& 24.63& 4.2& \underline{0.31}\\
    \textbf{\method{}} (Ours) & \underline{$0.19 \pm 0.04$}& $\mathbf{22.12 \pm 7.43}$& $\mathbf{2.14 \pm 0.6}$& \underline{$0.563 \pm 0.15$}& $\mathbf{2.68 \pm 0.4}$& \underline{$0.40 \pm 0.02$}& $\mathbf{0.81 \pm 0.44}$& $\mathbf{0.67 \pm 0.01}$\\
    \bottomrule
  \end{tabular}%
  }
\end{table*}

\begin{figure*}
    \centering
    \includegraphics[width=1\linewidth]{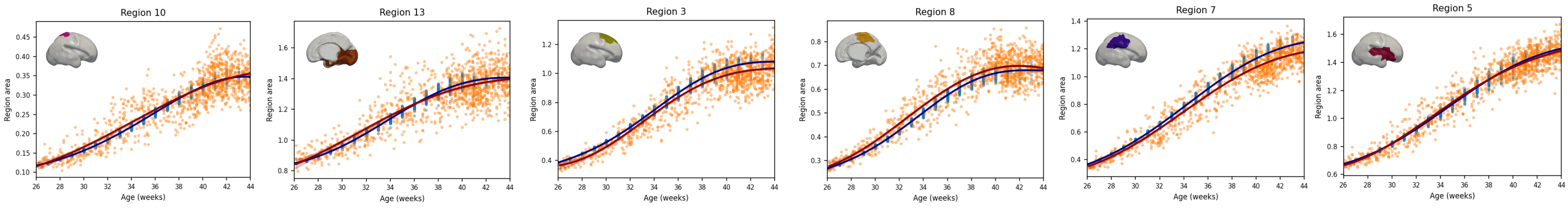}
    \caption{Regional Surface area growth comparison of \method{} against the population average.}
    \label{fig:regional_SA}
\end{figure*}

Crucially, because FiLM modulates the input neurons dynamically via $\gamma_0(t)$, it directly controls the amplitude of these harmonics over time. Specifically, for a given frequency $\langle l, W^0\rangle$ in the first hidden activation $h^1_j$, the following bound holds:
\begin{equation}\label{eq:thm-1}
|\alpha_{j,l}(t)|\leq D_{j,l}(\theta_1)\prod_{p=1}^{m}|\gamma_{0,p}(t)|^{|l_p|},
\end{equation}
where $D_{j,k}$ depend only on the weights of the SIREN MLP.
More details are presented in the Supplementary material.
As seen in Fig.~\ref{fig:film-ablation} (first row), the impact of frequency $\langle l, W^0\rangle$ on $v_\theta$ across time is modulated by $\gamma_0$. At early gestational stages, most frequencies remain
largely unchanged, as indicated by the purple curves concentrated around
$\gamma_0 = 1$. At later stages, $\gamma_0$ increasingly amplifies them, as
reflected by the larger density of yellow curves with $\gamma_0 > 1$.
% Conversely, $\gamma_2$ boosts the weights of SIREN's outer linear layer at early gestational weeks,  scale in primary folding and reduces it across time.
% \input{sec/method_redo}

\section{Experiments}

\subsection{Data and Preprocessing} \label{sec-data_and_preprocessing}

All experiments used data from the developing Human Connectome Project (dHCP) neonatal and fetal release \citep{makropoulos_developing_2018,Edwards2022-uo, pmlr-v315-grigorescu26a}. We processed 1005 subjects scanned cross-sectionally between 26-44 weeks (used for calculating population priors), with 96 subjects scanned twice for longitudinal data (used for training and validation). We extracted cortical surface meshes using a deep-learning-based surface extraction pipeline \citep{ma_developing_2025-1,pmlr-v315-grigorescu26a}. 

Deriving population priors (Secs.~\ref{sec-geometric-loss} and ~\ref{sec-population-priors}) requires anatomical correspondence across the population data. Spherical registration \citep{suliman_unsupervised_2023, yeo_spherical_2010, zhao_s3reg_2021, robinson_multimodal_2018} is typically used for this: moving and target surfaces are projected onto a sphere, vertices on the sphere are then warped to align cortical features (curvature/sulcal depth), and the warp is projected back to the anatomical mesh to yield a resampled surface with vertex correspondence. However, cortical registration is fundamentally ill-posed due to variable secondary and tertiary folding. We therefore follow standard neuroimaging protocols using Multimodal Surface Matching (MSM)~\citep{10.1007/978-3-031-73480-9_25,Robinson2014-ck,Besenczi2024-ar} driven by sulcal depth. Individual surfaces are first registered to age-matched weekly population templates (systematic group averages derived from population data at each gestational week from 26 to 44). Because each weekly template is also registered to a common week-40 template, we compose these mappings to propagate each subject from its age-matched template space into the shared week-40 reference space. This yields population data which has vertex correspondence. All the templates were generated according to the procedures described in \citep{Liang2025-mu,Williams2023-qe,BOZEK201811}

To isolate folding-induced tangential expansion from global brain scaling, MRI scan of each subject are affinely aligned to the volumetric MNI template~\citep{Mazziotta2001-he} using ANTs~\citep{avants_symmetric_2008}. This transformation is then used to align the surfaces. Then they are centered at the origin, normalized to $[-1, 1]$, and resampled to a standard icosahedron-5 resolution ($|\mathcal{V}| = 10{,}242$, $|\mathcal{F}| = 20{,}480$). Compounding registration errors and biological heterogeneity preclude exact point-to-point correspondence; thus, these approximate correspondences are pre-computed offline and used offline to compute population-averaged priors, absorbing individual variance and alignment noise. Note that all subsequent deformation experiments evaluate unregistered mesh pairs to avoid fold formation biases due to registration-induced distortion. The approximate vertex correspondence generated using registration are used to generate the population priors, which are subsequently resampled to $\mathcal{M}_0$ for vector field optimization.

\subsection{Experiment setup and evaluation metrics}
 We initialize all deformation trajectories from a week $26$ template surface. For subjects that are sampled twice longitudinally, their follow-up scan serves as the subject-specific target surface $\mathcal{M}_1$ and the first scan is used for validation. We compare with surface reconstruction methods CoTAN\citep{10.1007/978-3-031-43901-8_30}, DDT\citep{wu_drawing_nodate}, mesh interpolation method Implicit\citep{sang_implicit_2025} and FEM based method \citep{tallinen_growth_2016} adapted with spatio-temporal growth maps. For all the trainings, we use a 3 layer MLP with sin activations in the first 2 layers and $\omega=20$. The FiLM MLP is a 3-layer MLP with ReLU activation. $\lambda_{lap},\lambda_{kin}$ and $\lambda_{hyper}$ are set to 10. $\lambda_{CD}$ and $\lambda_{freq}$ is set to $10^4$ and $5\times10^{-4}$ respectively. All trainings are done with Adam optimizer with learning rate = $0.001$ for 1500 epochs. Euler's method is used for ODE integration.
 Model performance along the reconstructed trajectory is evaluated through both quantitative (Tab.\ref{tab:surface_evolution_results}) and qualitative validation frameworks:

\noindent\textbf{Quantitative Validation}
\begin{itemize}
    \item \textbf{Reconstruction Accuracy:} For longitudinal subjects with intermediate acquisitions, we compute the Chamfer Distance ($CD_I$) and varifold-based Sliced Wasserstein Distance ($SWD_I$)
~\citep{le_diffeomorphic_2023}, between the ground-truth first scan and the corresponding predicted surface generated at the identical chronological age. We calculate the same metrics ($CD_T$ and $SWD_T$) between the reconstructed target surface and the ground-truth target surface.
    \item \textbf{Longitudinal Consistency:} We trained a transformer-based surface-based age regressor on independent cross-sectional data to predict morphological age from cortical geometry. Longitudinal plausibility is quantified by computing the Mean Absolute Error (MAE) between the regressed biological age and the gestational age corresponding to each sampled time during interpolation.
    \item \textbf{Feature Alignment:} To evaluate folding pattern consistency, we assess structural alignment between the terminal predicted surface $\mathcal{M}_0^{t_k}$ and the input surface $\mathcal{M}_0$ using Normalized Cross-Correlation ($NCC_{input}$) computed over mean curvature maps.
\end{itemize}

\noindent\textbf{Qualitative and Morphometric Validation}
\begin{itemize}
    \item \textbf{Normative Trajectory Fidelity:} We evaluate whether the simulated trajectories follow normative population trends across gestation by benchmarking trajectory-derived surface metrics, specifically total cortical surface area (Fig.~\ref{fig:surface_area}), regional surface area (Fig.~\ref{fig:regional_SA})  and degree of folding through gyrification index (GI) (Fig.~\ref{fig:GI}) - against population growth curves.

\begin{figure}[t]
    \centering
    \includegraphics[width=0.8\linewidth]{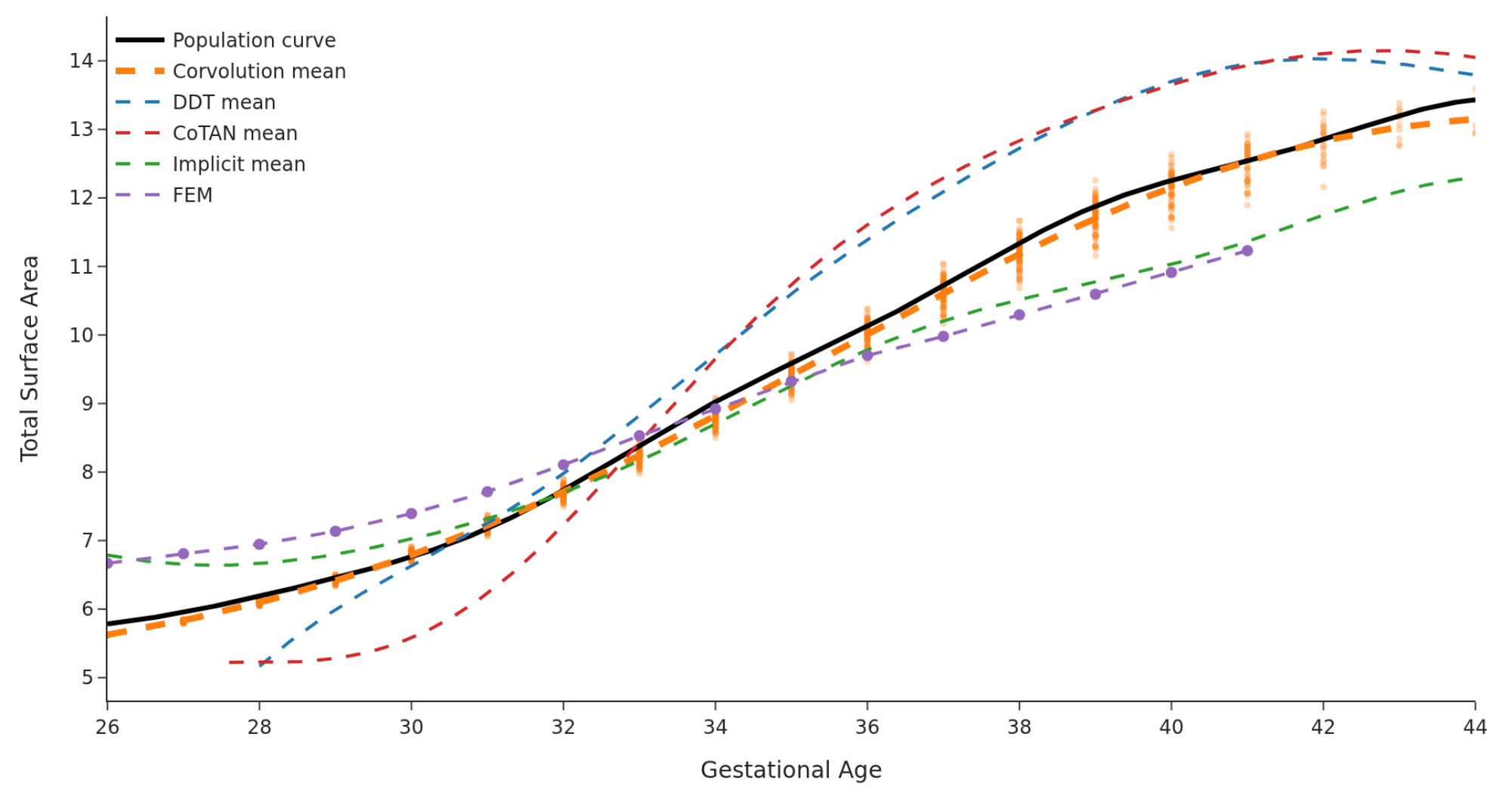}
    \caption{\method{} generated trajectories closely follow population level total surface area trajectory across time. Zoom required.}
    \label{fig:surface_area}
\end{figure}

    \begin{figure}[t]
    \centering
    \includegraphics[width=0.8\linewidth]{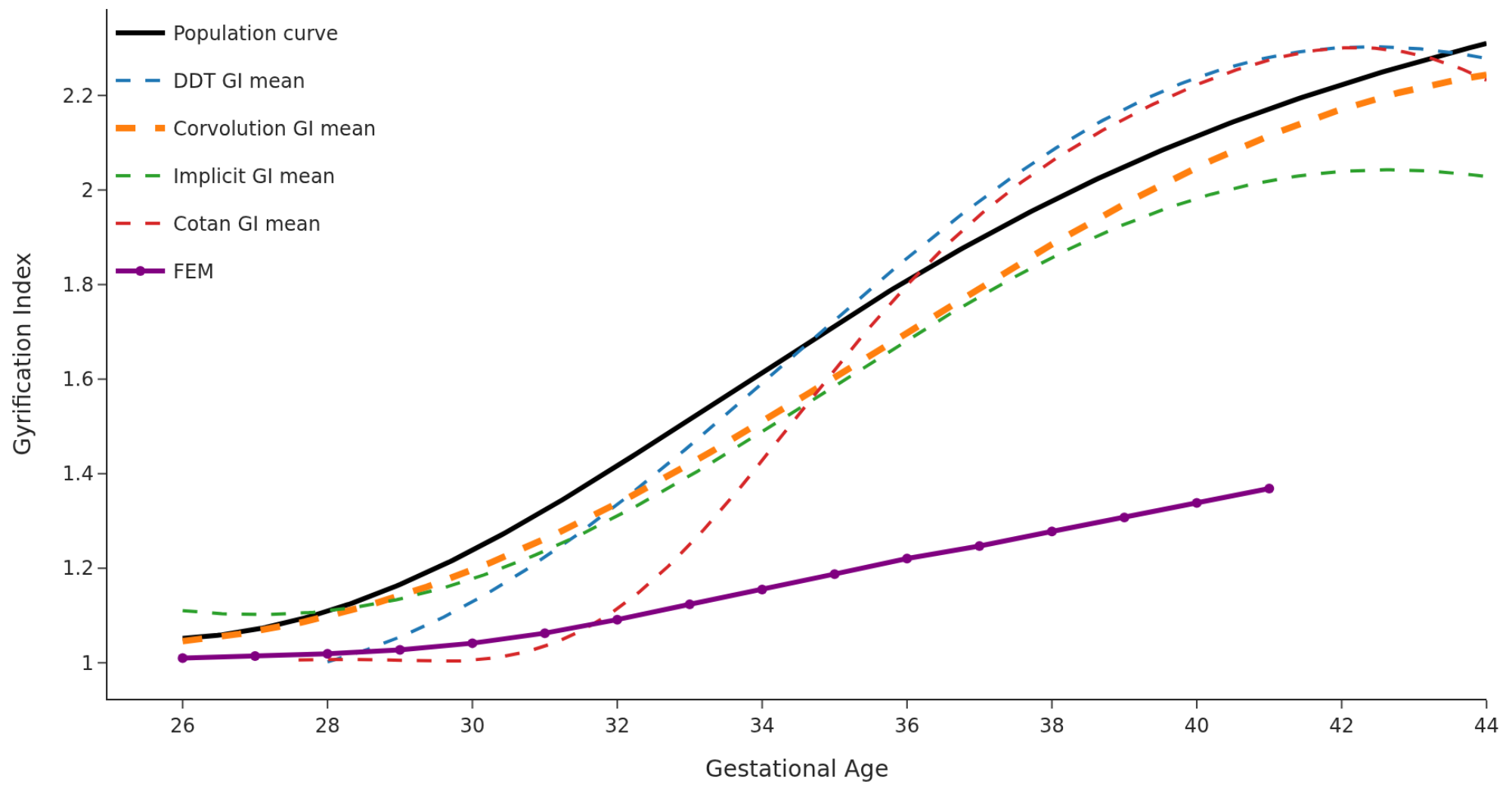}
    \caption{\method{} closely follows the population gyrification index. This tells us that \method{} folds the cortices by the correct amount. Zoom required.}
    \label{fig:GI}
\end{figure}

% Float type 'table*' is used on purpose (caption is typeset/numbered as a Figure):
% it keeps this wide figure from being queued behind the single-column Fig. 7,
% so it can sit at the top of the page after the text that cites it.
\begin{table*}[!t]
    \captionsetup{type=figure}
    \centering
    \includegraphics[width=1\linewidth]{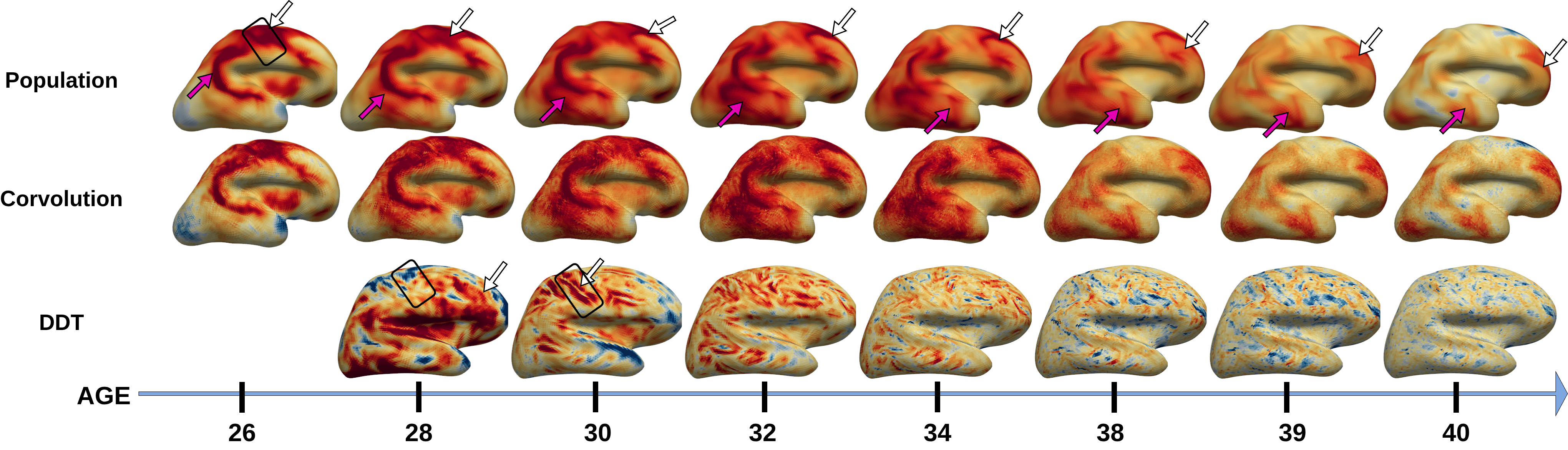}
    \caption{Growth maps comparing \method{} and DDT: darker colors indicate higher values; blue shows shrinkage and red expansion. White and magenta arrows mark two growth progression paths absent in DDT. Black rectangles highlight central sulcus growth, peaking at age 26 in the population map but at age 30 in DDT maps.}
    \label{fig:growthmaps}
\end{table*}

    \item \textbf{Spectral Hierarchical Folding:} The chronological emergence of primary, secondary, and tertiary sulcal folds is benchmarked across frequency bands against normative spectral charts (Fig.~\ref{fig:spectral_bands}).
    \item \textbf{Spatiotemporal Growth Dynamics:} Local areal expansion rates are evaluated qualitatively via visual inspection of spatial patterns (Fig.~\ref{fig:growthmaps}).
\end{itemize}

\subsection{Results}\label{sec:results}
Tab.\ref{tab:surface_evolution_results} reports quantitative metrics. Note that FEM results are reported for a single simulation due to the multi-day runtime per run. \method{} generates intermediate meshes that are closer to the ground-truth meshes, as indicated by lower $CD_I$ and $SWD_I$. Its reconstruction of the target mesh is comparable, as reflected by similar $CD_T$ and $SWD_T$. The method also adheres closely to the expected spectral population trend, evidenced by lower Band MAE values. Furthermore, reduced error in age prediction (Age MAE) supports the longitudinal consistency of the generated trajectories. Vertex correspondence means each vertex maps to the same anatomical location across the surfaces. A high $NCC_{input}$ for \method{} indicates that vertices in $\mathcal{M}_0$ and $\widehat{\mathcal{M}_1}$ represent the same structures, unlike the comparison methods, which lose correspondence.

Fig.~\ref{fig:surface_area} and Fig.~\ref{fig:GI} indicate that the trajectories produced by \method{} align well with the population-level curves, suggesting that the intermediate surfaces exhibit an appropriate degree of folding and expansion. Fig. \ref{fig:spectral_bands} further shows that the generated trajectories follow the spectral normative chart, resulting in the right amount of primary, secondary, and tertiary folds in the correct temporal order. Prior work has shown that growth maps differ across cohorts (e.g., term vs. preterm) \citep{Da_Silva2025-as}, making it essential to capture the correct growth pattern. Fig. \ref{fig:growthmaps} shows the growth map for one generated trajectory, which closely matches the population-prior growth map and follows normal growth (white \& magenta arrows), unlike DDT, which exhibits distorted patterns. Although \method{} is trained on these growth maps, this highlights the need to constrain growth with a prior, as purely data-driven methods like DDT may fail to capture it. Growth maps for other methods are provided in the Supplementary material.
\subsection{Ablation}

\begin{table}[t]

  \centering
  \caption{Ablation}
  \label{tab:ablation}
  \resizebox{1.0\columnwidth}{!}{%
  \begin{tabular}{@{}lcc@{}}
  \toprule
    
    Method & $\text{CD}_{I}\,(10^{-2})\downarrow$ & $\text{CD}_{T}\,(10^{-2})\downarrow$ \\
    \hline
       
    Time-Concat ($\omega=10$)& $3.6 \pm 0.94$& $2.3 \pm 0.71$\\
  
    No $\mathcal{L}_{\mathrm{freq}}$ & $3.3 \pm 0.54$& $0.59 \pm 0.16 $\\

    \textbf{\method{}} & $\mathbf{2.14 \pm 0.6}$& $\mathbf{0.56 \pm 0.15}$\\

    \bottomrule
  \end{tabular}%
  }
\end{table}

In Tab. \ref{tab:ablation}, we show ablation with concatenation-based time conditioning. We observe that the model becomes unstable with $\omega=20$, therefore we reduce it to 10. We see that the model is not able to reconstruct the target surface, even after 2500 epochs, resulting in higher $CD_T$, which in turn leads to high $CD_I$. We then compare the effect of $\mathcal{L}_{\mathrm{freq}}$. We see that the model is able to reconstruct the target surface, but due to mismatch in the temporal activation of the frequencies, $CD_I$ decreases. Additional ablation studies and results demonstrating the need for FiLM conditioning in the sequential formation of folds, as well as visual results for concatenation-based time conditioning, are provided in the Supplementary material.

\section{Conclusion}
We introduced \method{}, a method that learns biologically meaningful deformation trajectories under scarce longitudinal observations and unknown governing PDE physics. This is enabled by the proposed hyper-elastic (spatial) loss and a spectral loss guided by population-based priors, with the model anchored between temporally distant cortical surfaces. \method{} folds the cortex in the appropriate sequence of primary, secondary, and tertiary folds, accurately estimating the intermediate time points while capturing population-level trends in surface area and gyrification index at both global and regional scales.

\method{} takes a step toward digital twins of the brain by modeling how an individual's brain grows. It can also serve as a critical step in deciphering mechanical parameters of growth in a data-driven finite element model.

Our formulation models the cortex as a hyperelastic material, following prior studies on cortical growth \citep{tallinen_growth_2016,HOU2025106934,osman_subject-specific_2025}. Even so, it would benefit from incorporating viscoelasticity to better capture brain mechanics. Similarly, our goal is to extend our work to represent the multiple layers of the brain and the interactions between them.

% We believe that this work will be of high interest to both the medical and computer vision/graphics community. Most of the works try to learn varying frequency of signals for image reconstruction such that all the necessary frequencies to reconstruct the image exist towards the end of training. They dont care about what set of frequencies  But here we extend the idea to learning a specified set of frequencies across time.
% \input{sec/llm_usage_statement}
{
    \small
    \bibliographystyle{ieeenat_fullname}
    \bibliography{main}

\begin{thebibliography}{68}
\providecommand{\natexlab}[1]{#1}
\providecommand{\url}[1]{\texttt{#1}}
\expandafter\ifx\csname urlstyle\endcsname\relax
  \providecommand{\doi}[1]{doi: #1}\else
  \providecommand{\doi}{doi: \begingroup \urlstyle{rm}\Url}\fi

\bibitem[noa()]{noauthor_as-rigid-as-possible_nodate}
As-rigid-as-possible shape interpolation.

\bibitem[Adams and Elhabian(2024)]{adams_point2ssm_2024}
Jadie Adams and Shireen Elhabian.
\newblock {Point2SSM}: {Learning} {Morphological} {Variations} of {Anatomies}
  from {Point} {Cloud}, 2024.
\newblock arXiv:2305.14486 [cs].

\bibitem[Alenyà et~al.(2022)Alenyà, Wang, Lefèvre, Auzias, Fouquet, Eixarch,
  Rousseau, and Camara]{alenya_computational_2022}
Mireia Alenyà, Xiaoyu Wang, Julien Lefèvre, Guillaume Auzias, Benjamin
  Fouquet, Elisenda Eixarch, François Rousseau, and Oscar Camara.
\newblock Computational pipeline for the generation and validation of
  patient-specific mechanical models of brain development.
\newblock \emph{Brain Multiphysics}, 3:\penalty0 100045, 2022.

\bibitem[Alsakabi et~al.(2025)Alsakabi, Mobeirek, Dolan, and
  Tonguz]{alsakabi_fm-siren_2025}
Mohammed Alsakabi, Wael Mobeirek, John~M. Dolan, and Ozan~K. Tonguz.
\newblock {FM}-{SIREN} \&amp; {FM}-{FINER}: {Implicit} {Neural}
  {Representation} {Using} {Nyquist}-based {Orthogonality}, 2025.
\newblock Version Number: 3.

\bibitem[Avants et~al.(2008)Avants, Epstein, Grossman, and
  Gee]{avants_symmetric_2008}
B.~B. Avants, C.~L. Epstein, M. Grossman, and J.~C. Gee.
\newblock Symmetric diffeomorphic image registration with cross-correlation:
  {Evaluating} automated labeling of elderly and neurodegenerative brain.
\newblock \emph{Medical Image Analysis}, 12\penalty0 (1):\penalty0 26--41,
  2008.

\bibitem[Bastian et~al.(2024)Bastian, Xie, Navab, and
  Lähner]{bastian_hybrid_2024}
Lennart Bastian, Yizheng Xie, Nassir Navab, and Zorah Lähner.
\newblock Hybrid {Functional} {Maps} for {Crease}-{Aware} {Non}-{Isometric}
  {Shape} {Matching}, 2024.
\newblock arXiv:2312.03678 [cs].

\bibitem[Besenczi et~al.(2024{\natexlab{a}})Besenczi, Guo, and
  Robinson]{10.1007/978-3-031-73480-9_25}
Renato Besenczi, Yourong Guo, and Emma~C. Robinson.
\newblock High performance groupwise cortical surface registration
  with multimodal surface matching.
\newblock In \emph{Biomedical Image Registration}, pages 321--332, Cham,
  2024{\natexlab{a}}. Springer Nature Switzerland.

\bibitem[Besenczi et~al.(2024{\natexlab{b}})Besenczi, Guo, and
  Robinson]{Besenczi2024-ar}
Renato Besenczi, Yourong Guo, and Emma~C Robinson.
\newblock High performance groupwise cortical surface registration with
  multimodal surface matching.
\newblock In \emph{Lecture Notes in Computer Science}, pages 321--332. Springer
  Nature Switzerland, Cham, 2024{\natexlab{b}}.

\bibitem[Botsch et~al.()Botsch, Pauly, Gross, and Kobbelt]{botsch_primo_nodate}
Mario Botsch, Mark Pauly, Markus Gross, and Leif Kobbelt.
\newblock {PriMo}: {Coupled} {Prisms} for {Intuitive} {Surface} {Modeling}.

\bibitem[Bozek et~al.(2018)Bozek, Makropoulos, Schuh, Fitzgibbon, Wright,
  Glasser, Coalson, O'Muircheartaigh, Hutter, Price, Cordero-Grande, Teixeira,
  Hughes, Tusor, Baruteau, Rutherford, Edwards, Hajnal, Smith, Rueckert,
  Jenkinson, and Robinson]{BOZEK201811}
Jelena Bozek, Antonios Makropoulos, Andreas Schuh, Sean Fitzgibbon, Robert
  Wright, Matthew~F. Glasser, Timothy~S. Coalson, Jonathan O'Muircheartaigh,
  Jana Hutter, Anthony~N. Price, Lucilio Cordero-Grande, Rui Pedro~A.G.
  Teixeira, Emer Hughes, Nora Tusor, Kelly~Pegoretti Baruteau, Mary~A.
  Rutherford, A.~David Edwards, Joseph~V. Hajnal, Stephen~M. Smith, Daniel
  Rueckert, Mark Jenkinson, and Emma~C. Robinson.
\newblock Construction of a neonatal cortical surface atlas using multimodal
  surface matching in the developing human connectome project.
\newblock \emph{NeuroImage}, 179:\penalty0 11--29, 2018.

\bibitem[Cao et~al.(2023)Cao, Roetzer, and Bernard]{Cao2023-bj}
Dongliang Cao, Paul Roetzer, and Florian Bernard.
\newblock Unsupervised learning of robust spectral shape matching.
\newblock \emph{ACM Trans. Graph.}, 42\penalty0 (4):\penalty0 1--15, 2023.

\bibitem[Cao et~al.(2024)Cao, Eisenberger, Amrani, Cremers, and
  Bernard]{cao_spectral_2024}
Dongliang Cao, Marvin Eisenberger, Nafie~El Amrani, Daniel Cremers, and Florian
  Bernard.
\newblock Spectral {Meets} {Spatial}: {Harmonising} {3D} {Shape} {Matching} and
  {Interpolation}, 2024.
\newblock arXiv:2402.18920.

\bibitem[Chen et~al.(2018)Chen, Rubanova, Bettencourt, and
  Duvenaud]{chen2018neural}
Ricky~TQ Chen, Yulia Rubanova, Jesse Bettencourt, and David~K Duvenaud.
\newblock Neural ordinary differential equations.
\newblock \emph{Advances in neural information processing systems}, 31, 2018.

\bibitem[da~Silva et~al.(2025)da~Silva, Liang, Garcia, Jorge~Cardoso, and
  Robinson]{Da_Silva2025-as}
Mariana da Silva, Kaili Liang, Kara~E Garcia, M Jorge~Cardoso, and Emma~C
  Robinson.
\newblock Differential patterns of cortical expansion in fetal and preterm
  brain development.
\newblock 2025.

\bibitem[Demirci et~al.(2023)Demirci, Jafarabadi, Wang, Wang, and
  Holland]{demirci_consistency_2023}
Nagehan Demirci, Fatemeh Jafarabadi, Xincheng Wang, Shuolun Wang, and Maria~A.
  Holland.
\newblock Consistency and variation in the placement of cortical folds: {A}
  perspective.
\newblock \emph{Brain Multiphysics}, 5:\penalty0 100080, 2023.

\bibitem[Dienye et~al.(2026)Dienye, Mihailov, Sanchez, Mart{\'\i}-Juan,
  L{\'o}pez, Pomar, Sichitiu, Dunet, Koob, Eixarch, Manchon, Girard, Milh,
  Germanaud, Gonzalez~Ballester, Camara, Piella, Bach~Cuadra, Rousseau,
  Lef{\`e}vre, Coulon, and Auzias]{Dienye2026.07.14.736987}
Harvey Dienye, Angeline Mihailov, Thomas Sanchez, Gerard Mart{\'\i}-Juan,
  Raquel~G L{\'o}pez, L{\'e}o Pomar, Joanna Sichitiu, Vincent Dunet, M{\'e}riam
  Koob, Elisenda Eixarch, Aurelie Manchon, Nadine Girard, Mathieu Milh, David
  Germanaud, Miguel~A. Gonzalez~Ballester, Oscar Camara, Gemma Piella,
  Meritxell Bach~Cuadra, Fran{\c c}ois Rousseau, Julien Lef{\`e}vre, Olivier
  Coulon, and Guillaume Auzias.
\newblock Characterization of fetal cortical development using spectral
  analysis of gyrification (spangy).
\newblock \emph{bioRxiv}, 2026.

\bibitem[Dimitrova et~al.(2021)Dimitrova, Pietsch, Ciarrusta, Fitzgibbon,
  Williams, Christiaens, Cordero-Grande, Batalle, Makropoulos, Schuh, Price,
  Hutter, Teixeira, Hughes, Chew, Falconer, Carney, Egloff, Tournier, McAlonan,
  Rutherford, Counsell, Robinson, Hajnal, Rueckert, Edwards, and
  O'Muircheartaigh]{dimitrova_preterm_2021}
Ralica Dimitrova, Maximilian Pietsch, Judit Ciarrusta, Sean~P. Fitzgibbon,
  Logan Z.~J. Williams, Daan Christiaens, Lucilio Cordero-Grande, Dafnis
  Batalle, Antonios Makropoulos, Andreas Schuh, Anthony~N. Price, Jana Hutter,
  Rui~PAG Teixeira, Emer Hughes, Andrew Chew, Shona Falconer, Olivia Carney,
  Alexia Egloff, J-Donald Tournier, Grainne McAlonan, Mary~A. Rutherford,
  Serena~J. Counsell, Emma~C. Robinson, Joseph~V. Hajnal, Daniel Rueckert,
  A.~David Edwards, and Jonathan O'Muircheartaigh.
\newblock Preterm birth alters the development of cortical microstructure and
  morphology at term-equivalent age.
\newblock \emph{NeuroImage}, 243:\penalty0 118488, 2021.

\bibitem[Dubois et~al.(2008)Dubois, Benders, Borradori-Tolsa, Cachia, Lazeyras,
  Ha-Vinh~Leuchter, Sizonenko, Warfield, Mangin, and
  Hüppi]{dubois_primary_2008}
J. Dubois, M. Benders, C. Borradori-Tolsa, A. Cachia, F. Lazeyras, R.
  Ha-Vinh~Leuchter, S.~V. Sizonenko, S.~K. Warfield, J.~F. Mangin, and P.~S.
  Hüppi.
\newblock Primary cortical folding in the human newborn: an early marker of
  later functional development.
\newblock \emph{Brain: A Journal of Neurology}, 131\penalty0 (Pt 8):\penalty0
  2028--2041, 2008.

\bibitem[Edwards et~al.(2022)Edwards, Rueckert, Smith, Abo~Seada, Alansary,
  Almalbis, Allsop, Andersson, Arichi, Arulkumaran, Bastiani, Batalle, Baxter,
  Bozek, Braithwaite, Brandon, Carney, Chew, Christiaens, Chung, Colford,
  Cordero-Grande, Counsell, Cullen, Cupitt, Curtis, Davidson, Deprez, Dillon,
  Dimitrakopoulou, Dimitrova, Duff, Falconer, Farahibozorg, Fitzgibbon, Gao,
  Gaspar, Harper, Harrison, Hughes, Hutter, Jenkinson, Jbabdi, Jones, Karolis,
  Kyriakopoulou, Lenz, Makropoulos, Malik, Mason, Mortari, Nosarti, Nunes,
  O'Keeffe, O'Muircheartaigh, Patel, Passerat-Palmbach, Pietsch, Price,
  Robinson, Rutherford, Schuh, Sotiropoulos, Steinweg, Teixeira, Tenev,
  Tournier, Tusor, Uus, Vecchiato, Williams, Wright, Wurie, and
  Hajnal]{Edwards2022-uo}
A~David Edwards, Daniel Rueckert, Stephen~M Smith, Samy Abo~Seada, Amir
  Alansary, Jennifer Almalbis, Joanna Allsop, Jesper Andersson, Tomoki Arichi,
  Sophie Arulkumaran, Matteo Bastiani, Dafnis Batalle, Luke Baxter, Jelena
  Bozek, Eleanor Braithwaite, Jacqueline Brandon, Olivia Carney, Andrew Chew,
  Daan Christiaens, Raymond Chung, Kathleen Colford, Lucilio Cordero-Grande,
  Serena~J Counsell, Harriet Cullen, John Cupitt, Charles Curtis, Alice
  Davidson, Maria Deprez, Louise Dillon, Konstantina Dimitrakopoulou, Ralica
  Dimitrova, Eugene Duff, Shona Falconer, Seyedeh-Rezvan Farahibozorg, Sean~P
  Fitzgibbon, Jianliang Gao, Andreia Gaspar, Nicholas Harper, Sam~J Harrison,
  Emer~J Hughes, Jana Hutter, Mark Jenkinson, Saad Jbabdi, Emily Jones,
  Vyacheslav Karolis, Vanessa Kyriakopoulou, Gregor Lenz, Antonios Makropoulos,
  Shaihan Malik, Luke Mason, Filippo Mortari, Chiara Nosarti, Rita~G Nunes,
  Camilla O'Keeffe, Jonathan O'Muircheartaigh, Hamel Patel, Jonathan
  Passerat-Palmbach, Maximillian Pietsch, Anthony~N Price, Emma~C Robinson,
  Mary~A Rutherford, Andreas Schuh, Stamatios Sotiropoulos, Johannes Steinweg,
  Rui Pedro Azeredo~Gomes Teixeira, Tencho Tenev, Jacques-Donald Tournier, Nora
  Tusor, Alena Uus, Katy Vecchiato, Logan Z~J Williams, Robert Wright, Julia
  Wurie, and Joseph~V Hajnal.
\newblock The developing human connectome project neonatal data release.
\newblock \emph{Front. Neurosci.}, 16:\penalty0 886772, 2022.

\bibitem[Eisenberger et~al.(2021)Eisenberger, Novotny, Kerchenbaum, Labatut,
  Neverova, Cremers, and Vedaldi]{eisenberger_neuromorph_2021}
Marvin Eisenberger, David Novotny, Gael Kerchenbaum, Patrick Labatut, Natalia
  Neverova, Daniel Cremers, and Andrea Vedaldi.
\newblock {NeuroMorph}: {Unsupervised} {Shape} {Interpolation} and
  {Correspondence} in {One} {Go}, 2021.
\newblock arXiv:2106.09431 [cs].

\bibitem[Garcia et~al.(2018)Garcia, Robinson, Alexopoulos, Dierker, Glasser,
  Coalson, Ortinau, Rueckert, Taber, Van~Essen, Rogers, Smyser, and
  Bayly]{garcia_dynamic_2018}
Kara~E. Garcia, Emma~C. Robinson, Dimitrios Alexopoulos, Donna~L. Dierker,
  Matthew~F. Glasser, Timothy~S. Coalson, Cynthia~M. Ortinau, Daniel Rueckert,
  Larry~A. Taber, David~C. Van~Essen, Cynthia~E. Rogers, Christopher~D. Smyser,
  and Philip~V. Bayly.
\newblock Dynamic patterns of cortical expansion during folding of the preterm
  human brain.
\newblock \emph{Proceedings of the National Academy of Sciences}, 115\penalty0
  (12):\penalty0 3156--3161, 2018.

\bibitem[Ge et~al.(2024)Ge, Yu, Qi, Fan, Chen, Gao, Haas, New, Boomsma,
  Brodaty, Brouwer, Buckner, Caseras, Crivello, Crone, Erk, Fisher, Franke,
  Glahn, Dannlowski, Grotegerd, Gruber, Hulshoff~Pol, Schumann, Tamnes, Walter,
  Wierenga, Jahanshad, Thompson, Frangou, and {ENIGMA Lifespan Working
  Group}]{Ge2024-yg}
Ruiyang Ge, Yuetong Yu, Yi~Xuan Qi, Yu-Nan Fan, Shiyu Chen, Chuntong Gao,
  Shalaila~S Haas, Faye New, Dorret~I Boomsma, Henry Brodaty, Rachel~M Brouwer,
  Randy Buckner, Xavier Caseras, Fabrice Crivello, Eveline~A Crone, Susanne
  Erk, Simon~E Fisher, Barbara Franke, David~C Glahn, Udo Dannlowski, Dominik
  Grotegerd, Oliver Gruber, Hilleke~E Hulshoff~Pol, Gunter Schumann,
  Christian~K Tamnes, Henrik Walter, Lara~M Wierenga, Neda Jahanshad, Paul~M
  Thompson, Sophia Frangou, and {ENIGMA Lifespan Working Group}.
\newblock Normative modelling of brain morphometry across the lifespan with
  {CentileBrain}: algorithm benchmarking and model optimisation.
\newblock \emph{Lancet Digit. Health}, 6\penalty0 (3):\penalty0 e211--e221,
  2024.

\bibitem[Germanaud et~al.(2012)Germanaud, Lefèvre, Toro, Fischer, Dubois,
  Hertz-Pannier, and Mangin]{GERMANAUD20121257}
David Germanaud, Julien Lefèvre, Roberto Toro, Clara Fischer, Jessica Dubois,
  Lucie Hertz-Pannier, and Jean-Francois Mangin.
\newblock Larger is twistier: Spectral analysis of gyrification (spangy)
  applied to adult brain size polymorphism.
\newblock \emph{NeuroImage}, 63\penalty0 (3):\penalty0 1257--1272, 2012.

\bibitem[Grigorescu et~al.(2026)Grigorescu, Xiao, Guo, Kyriakopoulou, Uus,
  Karolis, Liang, Suliman, Ma, Rueckert, Kainz, Edwards, Hajnal, Rutherford,
  Deprez, and Robinson]{pmlr-v315-grigorescu26a}
Irina Grigorescu, Jiaxin Xiao, Yourong Guo, Vanessa Kyriakopoulou, Alena Uus,
  Vyacheslav Karolis, Kaili Liang, Mohamed~A. Suliman, Qiang Ma, Daniel
  Rueckert, Bernhard Kainz, A.~David Edwards, Joseph~V. Hajnal, Mary
  Rutherford, Maria Deprez, and Emma~C. Robinson.
\newblock Sud-cotan: Sulcal depth-guided anatomically consistent fetal cortical
  surface reconstruction.
\newblock In \emph{Proceedings of The 9th International Conference on Medical
  Imaging with Deep Learning}, pages 3374--3396. PMLR, 2026.

\bibitem[Guo et~al.(2026)Guo, Suliman, Williams, Besenczi, Liang, Dahan,
  Kyriakopoulou, McAlonan, Hammers, O'Muircheartaigh, and Robinson]{Guo2026-pn}
Yourong Guo, Mohamed~A Suliman, Logan Z~J Williams, Renato Besenczi, Kaili
  Liang, Simon Dahan, Vanessa Kyriakopoulou, Grainne~M McAlonan, Alexander
  Hammers, Jonathan O'Muircheartaigh, and Emma~C Robinson.
\newblock Motifs of brain cortical folding from birth to adulthood.
\newblock \emph{Nat. Commun.}, 2026.

\bibitem[Hartshorne et~al.(2025)Hartshorne, Paul, Shardlow, and
  Campbell]{hartshorne_arc-flow_2025}
Adam Hartshorne, Allen Paul, Tony Shardlow, and Neill D.~F. Campbell.
\newblock {ARC}-{Flow} : {Articulated}, {Resolution}-{Agnostic},
  {Correspondence}-{Free} {Matching} and {Interpolation} of {3D} {Shapes}
  {Under} {Flow} {Fields}, 2025.
\newblock arXiv:2503.02606 [cs].

\bibitem[Hertz et~al.(2021)Hertz, Perel, Giryes, Sorkine-Hornung, and
  Cohen-Or]{3540261.3540936}
Amir Hertz, Or Perel, Raja Giryes, Olga Sorkine-Hornung, and Daniel Cohen-Or.
\newblock Sape: spatially-adaptive progressive encoding for neural
  optimization.
\newblock In \emph{Proceedings of the 35th International Conference on Neural
  Information Processing Systems}, Red Hook, NY, USA, 2021. Curran Associates
  Inc.

\bibitem[Hou et~al.(2025)Hou, Filla, Chen, Razavi, Zhu, Liu, and
  Wang]{HOU2025106934}
Jixin Hou, Nicholas Filla, Xianyan Chen, Mir~Jalil Razavi, Dajiang Zhu,
  Tianming Liu, and Xianqiao Wang.
\newblock Exploring hyperelastic material model discovery for human brain
  cortex: Multivariate analysis vs. artificial neural network approaches.
\newblock \emph{Journal of the Mechanical Behavior of Biomedical Materials},
  165:\penalty0 106934, 2025.

\bibitem[Hou et~al.(2026)Hou, Wu, Jiang, Wu, Zhang, Zhu, Gao, Razavi, Liu,
  Kuhl, Li, and Wang]{hou_biophysical_2026}
Jixin Hou, Zhengwang Wu, Kun Jiang, Taotao Wu, Lu Zhang, Dajiang Zhu, Wei Gao,
  Mir~Jalil Razavi, Tianming Liu, Ellen Kuhl, Gang Li, and Xianqiao Wang.
\newblock Biophysical modeling of anatomically realistic prenatal cortical
  folding development.
\newblock \emph{Nature Communications}, 2026.

\bibitem[Iyer and Elhabian(2023)]{iyer_mesh2ssm_2023}
Krithika Iyer and Shireen Elhabian.
\newblock {Mesh2SSM}: {From} {Surface} {Meshes} to {Statistical} {Shape}
  {Models} of {Anatomy}, 2023.
\newblock arXiv:2305.07805 [cs].

\bibitem[Le et~al.(2023)Le, Nguyen, Sun, Han, Ho, and
  Xie]{le_diffeomorphic_2023}
Tung Le, Khai Nguyen, Shanlin Sun, Kun Han, Nhat Ho, and Xiaohui Xie.
\newblock Diffeomorphic {Mesh} {Deformation} via {Efficient} {Optimal}
  {Transport} for {Cortical} {Surface} {Reconstruction}.
\newblock 2023.

\bibitem[Liang et~al.(2025)Liang, Guo, Williams, Besenczi, Sun, Leoni, Ma,
  Rueckert, Dazzan, Edwards, Robinson, and Nosarti]{Liang2025-mu}
Kaili Liang, Yourong Guo, Logan Williams, Renato Besenczi, Zeyuan Sun,
  Marguerite Leoni, Qiang Ma, Daniel Rueckert, Paola Dazzan, David Edwards,
  Emma Robinson, and Chiara Nosarti.
\newblock A cortical signature of very preterm birth across development and its
  association with neurodevelopmental outcomes.
\newblock 2025.

\bibitem[Lindell et~al.(2022)Lindell, Van~Veen, Park, and
  Wetzstein]{lindell2021bacon}
David~B. Lindell, Dave Van~Veen, Jeong~Joon Park, and Gordon Wetzstein.
\newblock Bacon: Band-limited coordinate networks for multiscale scene
  representation.
\newblock In \emph{CVPR}, 2022.

\bibitem[Litany et~al.(2017)Litany, Remez, Rodol{\`a}, Bronstein, and
  Bronstein]{Litany2017-eg}
Or Litany, Tal Remez, Emanuele Rodol{\`a}, Alex~M Bronstein, and Michael~M
  Bronstein.
\newblock Deep functional maps: Structured prediction for dense shape
  correspondence.
\newblock 2017.

\bibitem[Liu et~al.(2023)Liu, Zhu, Zhang, Fu, Deng, Ma, Guo, and
  Cao]{liu_finer_2023}
Zhen Liu, Hao Zhu, Qi Zhang, Jingde Fu, Weibing Deng, Zhan Ma, Yanwen Guo, and
  Xun Cao.
\newblock {FINER}: {Flexible} spectral-bias tuning in {Implicit} {NEural}
  {Representation} by {Variable}-periodic {Activation} {Functions}, 2023.
\newblock arXiv:2312.02434 [cs].

\bibitem[Ma et~al.(2023)Ma, Li, Kyriakopoulou, Hajnal, Robinson, Kainz, and
  Rueckert]{10.1007/978-3-031-43901-8_30}
Qiang Ma, Liu Li, Vanessa Kyriakopoulou, Joseph~V. Hajnal, Emma~C. Robinson,
  Bernhard Kainz, and Daniel Rueckert.
\newblock Conditional temporal attention networks for neonatal cortical surface
  reconstruction.
\newblock In \emph{Medical Image Computing and Computer Assisted Intervention
  -- MICCAI 2023}, pages 312--322, Cham, 2023. Springer Nature Switzerland.

\bibitem[Ma et~al.(2025)Ma, Liang, Li, Masui, Guo, Nosarti, Robinson, Kainz,
  and Rueckert]{ma_developing_2025-1}
Qiang Ma, Kaili Liang, Liu Li, Saga Masui, Yourong Guo, Chiara Nosarti, Emma~C.
  Robinson, Bernhard Kainz, and Daniel Rueckert.
\newblock The {Developing} {Human} {Connectome} {Project}: {A} fast deep
  learning-based pipeline for neonatal cortical surface reconstruction.
\newblock \emph{Medical Image Analysis}, 100:\penalty0 103394, 2025.

\bibitem[Makropoulos et~al.(2018)Makropoulos, Robinson, Schuh, Wright,
  Fitzgibbon, Bozek, Counsell, Steinweg, Vecchiato, Passerat-Palmbach, Lenz,
  Mortari, Tenev, Duff, Bastiani, Cordero-Grande, Hughes, Tusor, Tournier,
  Hutter, Price, Teixeira, Murgasova, Victor, Kelly, Rutherford, Smith,
  Edwards, Hajnal, Jenkinson, and Rueckert]{makropoulos_developing_2018}
Antonios Makropoulos, Emma~C. Robinson, Andreas Schuh, Robert Wright, Sean
  Fitzgibbon, Jelena Bozek, Serena~J. Counsell, Johannes Steinweg, Katy
  Vecchiato, Jonathan Passerat-Palmbach, Gregor Lenz, Filippo Mortari, Tencho
  Tenev, Eugene~P. Duff, Matteo Bastiani, Lucilio Cordero-Grande, Emer Hughes,
  Nora Tusor, Jacques-Donald Tournier, Jana Hutter, Anthony~N. Price, Rui Pedro
  A.~G. Teixeira, Maria Murgasova, Suresh Victor, Christopher Kelly, Mary~A.
  Rutherford, Stephen~M. Smith, A.~David Edwards, Joseph~V. Hajnal, Mark
  Jenkinson, and Daniel Rueckert.
\newblock The developing human connectome project: {A} minimal processing
  pipeline for neonatal cortical surface reconstruction.
\newblock \emph{NeuroImage}, 173:\penalty0 88--112, 2018.

\bibitem[Mansour~L et~al.(2025)Mansour~L, Di~Biase, Yan, Xue,
  Venketasubramanian, Chong, Alexander-Bloch, Chen, Zhou, Yeo, and
  Zalesky]{mansour_l_spectral_2025}
Sina Mansour~L, Maria~A Di~Biase, Hongwei Yan, Aihuiping Xue, Narayanaswamy
  Venketasubramanian, Eddie Chong, Aaron Alexander-Bloch, Christopher Chen,
  Juan~Helen Zhou, B.T.~Thomas Yeo, and Andrew Zalesky.
\newblock Spectral normative modeling of brain structure.
\newblock \emph{medRxiv}, page 2025.01.16.25320639, 2025.

\bibitem[Mazziotta et~al.(2001)Mazziotta, Toga, Evans, Fox, Lancaster, Zilles,
  Woods, Paus, Simpson, Pike, Holmes, Collins, Thompson, MacDonald, Iacoboni,
  Schormann, Amunts, Palomero-Gallagher, Geyer, Parsons, Narr, Kabani,
  Le~Goualher, Boomsma, Cannon, Kawashima, and Mazoyer]{Mazziotta2001-he}
J Mazziotta, A Toga, A Evans, P Fox, J Lancaster, K Zilles, R Woods, T Paus, G
  Simpson, B Pike, C Holmes, L Collins, P Thompson, D MacDonald, M Iacoboni, T
  Schormann, K Amunts, N Palomero-Gallagher, S Geyer, L Parsons, K Narr, N
  Kabani, G Le~Goualher, D Boomsma, T Cannon, R Kawashima, and B Mazoyer.
\newblock A probabilistic atlas and reference system for the human brain:
  International consortium for brain mapping ({ICBM}).
\newblock \emph{Philos. Trans. R. Soc. Lond. B Biol. Sci.}, 356\penalty0
  (1412):\penalty0 1293--1322, 2001.

\bibitem[Novello et~al.(2025)Novello, Aldana, Araujo, and
  Velho]{novello2025tuning}
Tiago Novello, Diana Aldana, Andre Araujo, and Luiz Velho.
\newblock Tuning the frequencies: Robust training for sinusoidal neural
  networks.
\newblock In \emph{2025 IEEE/CVF Conference on Computer Vision and Pattern
  Recognition (CVPR)}, pages 3071--3080. IEEE, 2025.

\bibitem[Osman et~al.(2025)Osman, Vink, Jalba, Schilling, and
  Chamberland]{osman_subject-specific_2025}
Besm Osman, Ruben Vink, Andrei Jalba, Kurt~G. Schilling, and Maxime
  Chamberland.
\newblock A subject-specific reversible folding model reveals geometry-driven
  white-matter organization.
\newblock \emph{bioRxiv: The Preprint Server for Biology}, page
  2025.12.10.693407, 2025.

\bibitem[Ovsjanikov et~al.(2012)Ovsjanikov, Ben-Chen, Solomon, Butscher, and
  Guibas]{Ovsjanikov2012-zf}
Maks Ovsjanikov, Mirela Ben-Chen, Justin Solomon, Adrian Butscher, and Leonidas
  Guibas.
\newblock Functional maps.
\newblock \emph{ACM Trans. Graph.}, 31\penalty0 (4):\penalty0 1--11, 2012.

\bibitem[Perez et~al.(2018)Perez, Strub, de~Vries, Dumoulin, and
  Courville]{perez2018film}
Ethan Perez, Florian Strub, Harm de Vries, Vincent Dumoulin, and Aaron~C.
  Courville.
\newblock Film: Visual reasoning with a general conditioning layer.
\newblock In \emph{AAAI}, 2018.

\bibitem[Robinson et~al.(2014)Robinson, Jbabdi, Glasser, Andersson, Burgess,
  Harms, Smith, Van~Essen, and Jenkinson]{Robinson2014-ck}
Emma~C Robinson, Saad Jbabdi, Matthew~F Glasser, Jesper Andersson, Gregory~C
  Burgess, Michael~P Harms, Stephen~M Smith, David~C Van~Essen, and Mark
  Jenkinson.
\newblock {MSM}: a new flexible framework for multimodal surface matching.
\newblock \emph{Neuroimage}, 100:\penalty0 414--426, 2014.

\bibitem[Robinson et~al.(2018)Robinson, Garcia, Glasser, Chen, Coalson,
  Makropoulos, Bozek, Wright, Schuh, Webster, Hutter, Price, Grande, Hughes,
  Tusor, Bayly, Van~Essen, Smith, Edwards, Hajnal, Jenkinson, Glocker, and
  Rueckert]{robinson_multimodal_2018}
Emma~C. Robinson, Kara Garcia, Matthew~F. Glasser, Zhengdao Chen, Timothy~S.
  Coalson, Antonios Makropoulos, Jelena Bozek, Robert Wright, Andreas Schuh,
  Matthew Webster, Jana Hutter, Anthony Price, Lucilio~Cordero Grande, Emer
  Hughes, Nora Tusor, Philip~V. Bayly, David~C. Van~Essen, Stephen~M. Smith,
  A.~David Edwards, Joseph Hajnal, Mark Jenkinson, Ben Glocker, and Daniel
  Rueckert.
\newblock Multimodal {Surface} {Matching} with {Higher}-{Order} {Smoothness}
  {Constraints}.
\newblock \emph{NeuroImage}, 167:\penalty0 453--465, 2018.

\bibitem[Sang et~al.(2025{\natexlab{a}})Sang, Canfes, Cao, Bernard, and
  Cremers]{sang_implicit_2025}
Lu Sang, Zehranaz Canfes, Dongliang Cao, Florian Bernard, and Daniel Cremers.
\newblock Implicit {Neural} {Surface} {Deformation} with {Explicit} {Velocity}
  {Fields}, 2025{\natexlab{a}}.
\newblock arXiv:2501.14038 [cs].

\bibitem[Sang et~al.(2025{\natexlab{b}})Sang, Canfes, Cao, Marin, Bernard, and
  Cremers]{sang_4deform_2025}
Lu Sang, Zehranaz Canfes, Dongliang Cao, Riccardo Marin, Florian Bernard, and
  Daniel Cremers.
\newblock {4Deform}: {Neural} {Surface} {Deformation} for {Robust} {Shape}
  {Interpolation}, 2025{\natexlab{b}}.
\newblock arXiv:2502.20208 [cs].

\bibitem[Saragadam et~al.(2022)Saragadam, Tan, Balakrishnan, Baraniuk, and
  Veeraraghavan]{saragadam2022miner}
Vishwanath Saragadam, Jasper Tan, Guha Balakrishnan, Richard Baraniuk, and
  Ashok Veeraraghavan.
\newblock Miner: Multiscale implicit neural representations.
\newblock In \emph{European Conf. Computer Vision}, 2022.

\bibitem[Scott et~al.(2011)Scott, Habas, Kim, Rajagopalan, Hamzelou,
  Corbett-Detig, Barkovich, Glenn, and Studholme]{Scott2011-cr}
Julia~A Scott, Piotr~A Habas, Kio Kim, Vidya Rajagopalan, Kia~S Hamzelou,
  James~M Corbett-Detig, A~James Barkovich, Orit~A Glenn, and Colin Studholme.
\newblock Growth trajectories of the human fetal brain tissues estimated from
  {3D} reconstructed in utero {MRI}.
\newblock \emph{Int. J. Dev. Neurosci.}, 29\penalty0 (5):\penalty0 529--536,
  2011.

\bibitem[Shabanov et~al.(2024)Shabanov, Govindarajan, Reading, Goli, Rebain,
  Yi, and Tagliasacchi]{10658398}
Akhmedkhan~Ahan Shabanov, Shrisudhan Govindarajan, Cody Reading, Lily Goli,
  Daniel Rebain, Kwang~Moo Yi, and Andrea Tagliasacchi.
\newblock { BANF: Band-Limited Neural Fields for Levels of Detail
  Reconstruction }.
\newblock In \emph{2024 IEEE/CVF Conference on Computer Vision and Pattern
  Recognition (CVPR)}, pages 20571--20580, Los Alamitos, CA, USA, 2024. IEEE
  Computer Society.

\bibitem[Sharp et~al.(2022)Sharp, Attaiki, Crane, and Ovsjanikov]{Sharp2022-ke}
Nicholas Sharp, Souhaib Attaiki, Keenan Crane, and Maks Ovsjanikov.
\newblock {DiffusionNet}: Discretization agnostic learning on surfaces.
\newblock \emph{ACM Trans. Graph.}, 41\penalty0 (3):\penalty0 1--16, 2022.

\bibitem[Sitzmann et~al.(2020)Sitzmann, Martel, Bergman, Lindell, and
  Wetzstein]{sitzmann_implicit_2020}
Vincent Sitzmann, Julien N.~P. Martel, Alexander~W. Bergman, David~B. Lindell,
  and Gordon Wetzstein.
\newblock Implicit {Neural} {Representations} with {Periodic} {Activation}
  {Functions}, 2020.
\newblock arXiv:2006.09661 [cs].

\bibitem[Solhtalab et~al.(2025)Solhtalab, Guo, Gholipour, Dai, and
  Razavi]{solhtalab_mechanics_2025}
Akbar Solhtalab, Yanchen Guo, Ali Gholipour, Weiying Dai, and Mir~Jalil Razavi.
\newblock Mechanics of the {Spatiotemporal} {Evolution} of {Sulcal} {Pits} in
  the {Folding} {Brain}.
\newblock \emph{Human Brain Mapping}, 46\penalty0 (13):\penalty0 e70332, 2025.

\bibitem[Suliman et~al.(2023)Suliman, Williams, Fawaz, and
  Robinson]{suliman_unsupervised_2023}
Mohamed~A. Suliman, Logan Z.~J. Williams, Abdulah Fawaz, and Emma~C. Robinson.
\newblock Unsupervised {Multimodal} {Surface} {Registration} with {Geometric}
  {Deep} {Learning}, 2023.
\newblock arXiv:2311.13022 [cs].

\bibitem[Tallinen et~al.(2014)Tallinen, Chung, Biggins, and
  Mahadevan]{tallinen_gyrification_2014}
Tuomas Tallinen, Jun~Young Chung, John~S. Biggins, and L. Mahadevan.
\newblock Gyrification from constrained cortical expansion.
\newblock \emph{Proceedings of the National Academy of Sciences}, 111\penalty0
  (35):\penalty0 12667--12672, 2014.

\bibitem[Tallinen et~al.(2016)Tallinen, Chung, Rousseau, Girard, Lefèvre, and
  Mahadevan]{tallinen_growth_2016}
Tuomas Tallinen, Jun~Young Chung, François Rousseau, Nadine Girard, Julien
  Lefèvre, and L. Mahadevan.
\newblock On the growth and form of cortical convolutions.
\newblock \emph{Nature Physics}, 12\penalty0 (6):\penalty0 588--593, 2016.

\bibitem[Wang et~al.(2025)Wang, Li, and Vaxman]{wang_canfields_2025}
Miaowei Wang, Changjian Li, and Amir Vaxman.
\newblock {CanFields}: {Consolidating} {Diffeomorphic} {Flows} for
  {Non}-{Rigid} {4D} {Interpolation} from {Arbitrary}-{Length} {Sequences},
  2025.
\newblock arXiv:2406.18582 [cs].

\bibitem[Watzenb{\"o}ck et~al.(2026)Watzenb{\"o}ck, Aletaha, Deman, Deimel,
  Eder, Jan\'{\i}\v{c}kov\'{a}, Janiczek, Mandl, Seeb{\"o}ck, Supp, Weiser, and
  Langs]{pmlr-v315-watzenbock26a}
Clemens Watzenb{\"o}ck, Daniel Aletaha, Micha{\"e}l Deman, Thomas Deimel, Jana
  Eder, Ivana Jan\'{\i}\v{c}kov\'{a}, Robert Janiczek, Peter Mandl, Philipp
  Seeb{\"o}ck, Gabriela Supp, Paul Weiser, and Georg Langs.
\newblock Chronological contrastive learning: Few-shot progression assessment
  in irreversible diseases.
\newblock In \emph{Proceedings of The 9th International Conference on Medical
  Imaging with Deep Learning}, pages 2795--2817. PMLR, 2026.

\bibitem[Welling et~al.(2020)Welling, Husen, Go, Groenenberg, Willemsen, Bijma,
  and Steegers-Theunissen]{WELLING2020105224}
Mila~S. Welling, Sofie~C. Husen, Attie~T.J.I. Go, Irene~A.L. Groenenberg,
  Sten~P. Willemsen, Hilmar~H. Bijma, and Régine~P.M. Steegers-Theunissen.
\newblock Growth trajectories of the human fetal brain in healthy and
  complicated pregnancies and associations with neurodevelopmental outcome in
  the early life course.
\newblock \emph{Early Human Development}, 151:\penalty0 105224, 2020.

\bibitem[Williams et~al.(2023)Williams, Fitzgibbon, Bozek, Winkler, Dimitrova,
  Poppe, Schuh, Makropoulos, Cupitt, O'Muircheartaigh, Duff, Cordero-Grande,
  Price, Hajnal, Rueckert, Smith, Edwards, and Robinson]{Williams2023-qe}
Logan Z~J Williams, Sean~P Fitzgibbon, Jelena Bozek, Anderson~M Winkler, Ralica
  Dimitrova, Tanya Poppe, Andreas Schuh, Antonios Makropoulos, John Cupitt,
  Jonathan O'Muircheartaigh, Eugene~P Duff, Lucilio Cordero-Grande, Anthony~N
  Price, Joseph~V Hajnal, Daniel Rueckert, Stephen~M Smith, A~David Edwards,
  and Emma~C Robinson.
\newblock Structural and functional asymmetry of the neonatal cerebral cortex.
\newblock \emph{Nat. Hum. Behav.}, 7\penalty0 (6):\penalty0 942--955, 2023.

\bibitem[Wu et~al.()Wu, Qu, Liu, Dai, Shi, Yu, Xiong, Liu, Xu, Xing, and
  Zhang]{wu_drawing_nodate}
Wenxuan Wu, Ruowen Qu, Zhongliang Liu, Zhuoyan Dai, Dongzi Shi, Sijin Yu, Tong
  Xiong, Shiping Liu, Xiangmin Xu, Xiaofen Xing, and Xin Zhang.
\newblock Drawing {Developmental} {Trajectory} from {Cortical} {Surface}
  {Reconstruction}.

\bibitem[Wu et~al.(2025)Wu, Qu, Liu, Dai, Shi, Yu, Xiong, Liu, Xu, Xing, and
  Zhang]{wu_drawing_2025}
Wenxuan Wu, Ruowen Qu, Zhongliang Liu, Zhuoyan Dai, Dongzi Shi, Sijin Yu, Tong
  Xiong, Shiping Liu, Xiangmin Xu, Xiaofen Xing, and Xin Zhang.
\newblock Drawing {Developmental} {Trajectory} {From} {Cortical} {Surface}
  {Reconstruction}.
\newblock In \emph{2025 {IEEE}/{CVF} {International} {Conference} on {Computer}
  {Vision} ({ICCV})}, pages 11026--11035, 2025.
\newblock ISSN: 2380-7504.

\bibitem[Xie et~al.(2015)Xie, Fang, Zhu, and Wong]{Xie2015-bt}
Jin Xie, Yi Fang, Fan Zhu, and Edward Wong.
\newblock Deepshape: Deep learned shape descriptor for {3D} shape matching and
  retrieval.
\newblock In \emph{2015 {IEEE} Conference on Computer Vision and Pattern
  Recognition ({CVPR})}. IEEE, 2015.

\bibitem[Xu et~al.(2022)Xu, Sun, Sun, Shi, Shen, Zhao, Luo, Li, Wang, and
  Wu]{Xu2022-fs}
Xinyi Xu, Cong Sun, Jiwei Sun, Wen Shi, Yao Shen, Ruoke Zhao, Wanrong Luo,
  Mingyang Li, Guangbin Wang, and Dan Wu.
\newblock Spatiotemporal atlas of the fetal brain depicts cortical
  developmental gradient.
\newblock \emph{J. Neurosci.}, 42\penalty0 (50):\penalty0 9435--9449, 2022.

\bibitem[Yeo et~al.(2010)Yeo, Sabuncu, Vercauteren, Ayache, Fischl, and
  Golland]{yeo_spherical_2010}
B.~T.~Thomas Yeo, Mert~R. Sabuncu, Tom Vercauteren, Nicholas Ayache, Bruce
  Fischl, and Polina Golland.
\newblock Spherical demons: fast diffeomorphic landmark-free surface
  registration.
\newblock \emph{IEEE transactions on medical imaging}, 29\penalty0
  (3):\penalty0 650--668, 2010.

\bibitem[Zhao et~al.(2021)Zhao, Wu, Wang, Lin, Xia, Shen, Wang, and
  Li]{zhao_s3reg_2021}
Fenqiang Zhao, Zhengwang Wu, Fan Wang, Weili Lin, Shunren Xia, Dinggang Shen,
  Li Wang, and Gang Li.
\newblock {S3Reg}: {Superfast} {Spherical} {Surface} {Registration} {Based} on
  {Deep} {Learning}.
\newblock \emph{IEEE transactions on medical imaging}, 40\penalty0
  (8):\penalty0 1964--1976, 2021.

\bibitem[Zhuravlev et~al.(2025)Zhuravlev, Lähner, and
  Golyanik]{zhuravlev_denoising_2025}
Aleksei Zhuravlev, Zorah Lähner, and Vladislav Golyanik.
\newblock Denoising {Functional} {Maps}: {Diffusion} {Models} for {Shape}
  {Correspondence}, 2025.
\newblock arXiv:2503.01845 [cs].

\end{thebibliography}
}

% \appendix
% \input{sec/X_suppl}
\end{document}